%% file: main.tex
\documentclass{article}

\usepackage{microtype}
\usepackage{graphicx}
\usepackage{subcaption}
\usepackage{booktabs}
\usepackage{tabularx}
\usepackage{xcolor}
\usepackage{hyperref}

\usepackage[preprint]{icml2027}

\usepackage{amsmath}
\usepackage{amssymb}
\usepackage{mathtools}
\usepackage{amsthm}
\usepackage[capitalize,noabbrev]{cleveref}

\input{macros}
\icmltrue
\arxivfalse
\anonymousfalse

\theoremstyle{result}
\newtheorem{theorem}{Theorem}[section]
\newtheorem{proposition}[theorem]{Proposition}
\newtheorem{lemma}[theorem]{Lemma}

\theoremstyle{definition}

\theoremstyle{remark}

\icmltitlerunning{How Deep Should We Retest?}

\hypersetup{colorlinks=true,linkcolor=deepblue,citecolor=forest,urlcolor=deepblue}
\input{authors}
\hypersetup{pdfsubject={Statistical learning theory and empirical Bayes decision making},pdfkeywords={Empirical Bayes, minimax regret, repeated feedback, adaptive sampling, Lean 4},pdfauthor={Zehao Lin, Erenkai Zhu, Xixuan Hao, Chenxu Du, Qishuai Wen, Kai Chen, Linyun Liu, Tianxiao Xu, Chunyu Li, Helan Hu, Juncheng Zhang, Zhenkai Ding, Bo Tang, Zhiyu Li, Shaobo Cui, Feiyu Xiong},pdftitle={How Deep Should We Retest? A Precision Phase Transition in Learning from Repeated Feedback}}
\begin{document}
\twocolumn[
  \thispagestyle{plain}
  \PreprintHeading
]
\begin{NoHyper}
\printAffiliationsAndNotice{}
\end{NoHyper}

\begin{abstract}
  \input{sections/00_abstract}
\end{abstract}

\input{sections/01_intro}
\input{sections/02_setup_related}
\input{sections/03_main_results}
\input{sections/04_proof_overview}

\input{sections/05_empirical}
\input{sections/06_discussion}

\input{sections/07_disclosures}

\clearpage
\setlength{\bibsep}{5.1pt plus 1pt minus 1pt}
\begingroup
\interlinepenalty=10000
\bibliography{references}
\bibliographystyle{retest}
\endgroup

\newpage
\appendix
\crefalias{section}{appendix}
\crefalias{subsection}{appendix}
\crefalias{subsubsection}{appendix}
\onecolumn
\input{sections/appendix/A_zero_retest}
\input{sections/appendix/A_linear}
\input{sections/appendix/B_early_stopping}
\input{sections/appendix/C_extensions}

\input{sections/appendix/D_lean_map}
\input{sections/appendix/E_experiments}
\input{sections/appendix/G_rates}

\input{sections/appendix/H_estimator}
\end{document}

%% file: macros.tex
\newif\ificml
\newif\ifarxiv
\newif\ifanonymous

\newcommand{\E}{\mathbb{E}}
\newcommand{\Prob}{\mathbb{P}}

\newcommand{\Var}{\operatorname{Var}}

\newcommand{\Bin}{\mathrm{Bin}}
\newcommand{\Hypergeom}{\mathrm{Hypergeom}}
\newcommand{\Bern}{\mathrm{Bern}}

\newcommand{\ind}{\mathbf{1}}
\newcommand{\KL}{D_{\mathrm{KL}}}
\newcommand{\TV}{\mathrm{TV}}
\newcommand{\RePart}{\operatorname{Re}}

\newcommand{\eps}{\varepsilon}
\newcommand{\Reg}{\mathcal{R}}

\newcommand{\Trans}{\mathcal{T}}
\newcommand{\Filt}{\mathcal{F}}
\newcommand{\Vopt}{V^{\star}}

\newcommand{\norm}[1]{\left\lVert #1\right\rVert}

\definecolor{deepblue}{HTML}{1D4569}
\definecolor{forest}{HTML}{006A63}
\graphicspath{{figures/}}
\newcommand{\Prb}{\mathbb P}
\newcommand{\RR}{\mathbb R}
\newcommand{\one}{\mathbf{1}}
\newcommand{\ee}{\mathrm e}
\newcommand{\ii}{\mathrm i}
\newcommand{\dd}{\,\mathrm d}
\newcommand{\floor}[1]{\lfloor #1\rfloor}
\newcommand{\pmax}[1]{[#1]_+}

\newcommand{\key}[1]{\textbf{\color{forest}#1}}
\newcommand{\Appstart}{\clearpage}
\allowdisplaybreaks[1]

\definecolor{mist}{HTML}{ECF5F4}
\newtheoremstyle{result}{9pt}{8pt}{\normalfont}{}{\bfseries\color{forest}}{}{\newline}{\thmname{#1}\thmnumber{ #2}\thmnote{\enspace\textnormal{\color{deepblue}\textbf{#3}}}}
\newenvironment{leadresult}
{\par\medskip\noindent\begin{minipage}{\linewidth}
{\color{forest}\hrule height 1.1pt}\vspace{4pt}}
{\par\vspace{4pt}{\color{forest}\hrule height .6pt}\end{minipage}\par\medskip}
\newcommand{\phasechart}{
\begingroup
\renewcommand{\arraystretch}{1.32}
\centering
\begin{tabular*}{\linewidth}{@{\extracolsep{\fill}}llll@{}}
\toprule
\key{Target regret} & \key{Training design} & \key{Training cost} & \key{Result}\\
\midrule
$\eps\ge 1/(4\sqrt n)$ & Use $K/n>p$ on the new task & Zero & \hyperref[prop:plugin]{Prop.~\ref*{prop:plugin}}\\
$\eps=a/\sqrt n$ & Split each $n$-trial record, no retests & $O_a(\eps^{-2})$ & \hyperref[thm:zero-retest]{Thm.~\ref*{thm:zero-retest}}\\
$\eps\sqrt n\to0$ & Allow at least $cn$ extra trials per task & $\Theta_c(\eps^{-2})$ & \hyperref[thm:linear-depth]{Thm.~\ref*{thm:linear-depth}}\\
$\eps\sqrt n\to0$ & Allow only $o(n)$ extra trials per task & $\omega(\eps^{-2})$ & \hyperref[thm:linear-depth]{Thm.~\ref*{thm:linear-depth}}\\
\bottomrule
\end{tabular*}\par
\endgroup}
\providecommand{\doi}[1]{\href{https://doi.org/#1}{doi: \nolinkurl{#1}}}

%% file: authors.tex
\newcommand{\Institution}[1]{\textsuperscript{\textcolor{forest}{\mdseries #1}}}
\newcommand{\Person}[2]{\mbox{\textbf{#1}\Institution{#2}}}
\newcommand{\PreprintHeading}{%
\begingroup
\centering
{\color{deepblue}\hrule height 1.1pt}
\vspace{8pt}
{\fontsize{19}{22}\selectfont\bfseries How Deep Should We Retest?\par}
\vspace{2pt}
{\fontsize{14}{17}\selectfont\bfseries A Precision Phase Transition in Learning from Repeated Feedback\par}
\vspace{8pt}
{\renewcommand{\arraystretch}{1.23}%
\begin{tabular*}{.92\textwidth}{@{\extracolsep{\fill}}cccc@{}}
\Person{Zehao Lin}{1,*} & \Person{Erenkai Zhu}{2} & \Person{Xixuan Hao}{1,3} & \Person{Chenxu Du}{1} \\
\Person{Qishuai Wen}{4} & \Person{Kai Chen}{1} & \Person{Linyun Liu}{1} & \Person{Tianxiao Xu}{1} \\
\Person{Chunyu Li}{1} & \Person{Helan Hu}{1} & \Person{Juncheng Zhang}{1} & \Person{Zhenkai Ding}{1} \\
\Person{Bo Tang}{1} & \Person{Zhiyu Li}{1} & \Person{Shaobo Cui}{2} & \Person{Feiyu Xiong}{1}
\end{tabular*}\par}
\vspace{8pt}
{\small
\Institution{1}\,MemTensor (Shanghai) Technology Co., Ltd.\qquad
\Institution{2}\,Shanghai Jiao Tong University\par
\vspace{1.5pt}
\Institution{3}\,The Hong Kong University of Science and Technology (Guangzhou)\qquad
\Institution{4}\,Beijing University of Posts and Telecommunications\par}
\vspace{4pt}
{\small\href{https://github.com/glin93/how-deep-should-we-retest}{\textbf{Lean proofs and experiments}\enspace github.com/glin93/how-deep-should-we-retest}\par}
\vspace{6pt}
{\color{deepblue}\hrule height .55pt}
\vspace{10pt}
\endgroup}
\makeatletter
\renewcommand{\printAffiliationsAndNotice}[1]{%
  \global\icml@noticeprintedtrue
  \begingroup\let\thefootnote\relax
  \footnotetext{\hspace*{-\footnotesep}\Institution{*}\,Corresponding author\enspace
    Zehao Lin \textless{}linzh@memtensor.cn\textgreater{}}%
  \endgroup}
\makeatother

%% file: sections/00_abstract.tex
After $n$ trials on a new task, should we try again or take a fallback with known success probability $p$?
For independent tasks with rates drawn from an unknown population and conditionally i.i.d. Bernoulli trials, \textbf{the law of $n+1$ outcomes identifies the optimal decision, yet learning it efficiently can require order $n$ extra trials per task.}
Splitting length-$n$ histories achieves regret $\eps=a/\sqrt n$ relative to the population oracle at cost $O_a(\eps^{-2})$ for any fixed $a>0$.
When $\eps\sqrt n\to0$, minimax cost over populations and public fallbacks is $\Theta(\eps^{-2})$ exactly when the retest allowance is $\Omega(n)$, even with adaptive sampling.
With two unknown task-dependent success rates, the cost rises to $\Theta(\sqrt n/\eps^2)$.
We verify all numbered results in Lean~4.

%% file: sections/01_intro.tex
\section{Introduction}
\label{sec:intro}

A language model solves a problem in four of eight attempts. Should we try again or switch to a solver that succeeds half the time? In a MATH500 replay~\citep{hazy2025math500}, the next attempt after such a tie succeeds 55.3\% of the time on levels 1--2 and 46.3\% on level 5 (\cref{tab:ties}). The same record favors opposite actions in the two populations.

We measure regret by the loss in success probability relative to an oracle that knows the population and sees the same attempts. On a fixed budget, should we sample more tasks or try each task more often?

\begin{figure}[!ht]
\centering
\ificml\includegraphics[width=\linewidth]{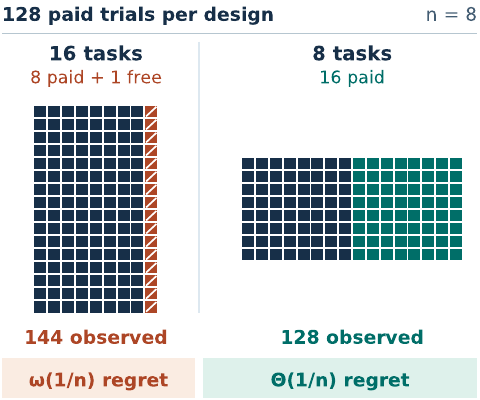}\fi
\caption{\textbf{Equal budgets, different guarantees.} Each row depicts one task for $n=8$, with free trials hatched. The bottom row compares minimax regret as $n$ grows (\cref{sec:linear-depth}).}
\label{fig:depth}
\end{figure}

With $2n^2$ paid trials, we can observe $2n$ tasks $n$ times each or $n$ tasks $2n$ times each. Give each short record one extra trial for free (\cref{fig:depth}). At $n=8$ the short design now sees 144 outcomes and the long design sees 128. Both see $n$ trials on the target task and face the same fallback $p=1/2$.

\textbf{As $n$ grows, the deeper design wins by an unbounded factor.} Its minimax regret is of order $1/n$. Even granting each short record $\lfloor n/\log n\rfloor$ free trials leaves that rate out of reach (\cref{thm:linear-depth}).

\ificml\begin{table*}[!t]
\centering\caption{\textbf{When do we need longer records?} The first two rows give sufficient designs at the sampling noise scale. Below that scale, a sublinear retest allowance makes the cost grow faster than $\eps^{-2}$ even if all retests are free. Costs take the worst case over populations and public fallbacks, with $a,c\in(0,1]$ fixed.}
\label{tab:transition}
\phasechart
\end{table*}\fi

\paragraph{One extra trial or a second block?}
Let $K$ count successes in $n$ trials and $Y'$ be the next outcome. Against a fallback of value $p$, the gain from continuing at count $k$, weighted by its frequency, is
\begin{equation}
 g_k=\E[(Y'-p)\ind\{K=k\}].
 \label{eq:one-extra-id}
\end{equation}
The binomial identity of \citet{robbins1956empirical} lets us recover the sign of every $g_k$, hence an optimal rule, from the population law at depth $n+1$. The procedure of \citet{gupta1984empirical} uses a second block of $n$ trials. \emph{How much of that block must we keep to learn at optimal cost?}

\paragraph{The role of precision.}
For regret $a/\sqrt n$ with fixed $a>0$, we can split the first $n$ trials and skip retesting. Once $\eps\sqrt n\to0$, allowing a linear number of extra trials per task is necessary and sufficient for optimal cost $O(\eps^{-2})$ (\cref{tab:transition}).

\paragraph{Why many counts matter.}
If two populations induce identical length-$n$ history laws, using the wrong population's rule costs at most $2^{-n}$ in regret (\cref{app:match}). To explain a gap at scale $1/n$, we instead keep the laws \emph{close} and reverse the preferred action at many counts (\cref{fig:witness}). Since the same training data govern every decision, one test controls the sum of these losses. With sublinear retesting, an optimal-cost learner would yield an entire function positive at $1$ but zero along the imaginary axis (\cref{sec:many-counts}).

How much must we actually spend on retests? Even with early stopping, achieving regret $1/n$ at $p=1/2$ with $O(n^2)$ trials but only $n^2/\log n$ retests requires a depth cap of at least order $n\log\log n$ (\cref{thm:early-stopping}).

%% file: sections/02_setup_related.tex
\section{Learning a decision from repeated trials}
\label{sec:setup}
\subsection{The decision and its cost}
\label{sec:model}

Each task draws a rate $q$ independently from an unknown Borel law $G$ on $[0,1]$ and yields conditionally independent $\Bern(q)$ trials. An independent target task has ordered history $Y$ with $K$ successes in $n$ trials. Given its training transcript $\Trans$ and $Y$, the learner continues with probability $a(\Trans,Y)$ and otherwise takes a fallback of known mean $p\in[0,1]$.

\begin{figure}[!ht]
\centering
\ificml
\includegraphics[width=\linewidth]{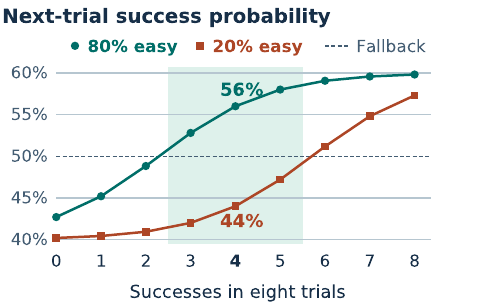}
\fi
\caption{\textbf{Why four successes can call for opposite actions.} Four successes in eight trials are equally likely on an easy task ($q=0.6$) and a hard one ($q=0.4$). Raising the share of easy tasks from 20\% to 80\% therefore raises the next-trial success probability after a tie from 0.44 to 0.56. Shading marks decisions that change at $p=1/2$.}
\label{fig:posterior}
\end{figure}

\paragraph{Regret.}
An oracle that knows $G$ and observes the same history continues when the posterior gain $\mu_K=\E_G[q-p\mid K]$ is positive. Its advantage over the learner is
\begin{equation}
 \Reg_G(a)=\E_G\big[(\mu_K)_+ - \mu_K a(\Trans,Y)\big].
 \label{eq:regret}
\end{equation}
The expectation covers both training and deployment. Since all orderings given $K$ are equally likely, only the count matters to the oracle. The binomial family has a monotone likelihood ratio in $K$, so $\mu_K$ is nondecreasing on occupied counts. The oracle thus uses a threshold whose location depends on $G$ (\cref{fig:posterior}). Our lower bounds allow arbitrary randomized rules on ordered histories.

\paragraph{Training budget.}
The learner pays for $n$ initial trials on each of $N$ independent tasks and can buy up to $\ell\le n$ more per task. Buying $B$ extra trials in total brings training cost to $C=nN+B$. The $n$ observations on the target task are common to the learner and oracle and excluded from $C$.

For the lower bound we charge only $nN$ and reveal all $n+\ell$ trials per task (\cref{fig:depth}). Since the learner can simulate any adaptive strategy on this pool by reading extra outcomes on demand, the bound also applies to selective retesting. \Cref{sec:early-stopping} also allows abandonment before trial $n$.

\paragraph{Population information.}
Write $h_j(k)=\Prb_G(K_j=k)$ for the count distribution after $j$ trials. The binomial identity of \citet[p.~161, Eq.~(37)]{robbins1956empirical} gives
\[
 g_k=\frac{k+1}{n+1}h_{n+1}(k+1)-p h_n(k).
\]
Given $k+1$ successes, the last trial succeeds with probability $(k+1)/(n+1)$. Since $g_k=h_n(k)\mu_k$ on occupied counts, a wrong decision at $k$ costs $|g_k|$ in regret.

\subsection{Related work}
\label{sec:related}
\begingroup\interlinepenalty=10000\relax
\paragraph{Binomial selection.}
Classical empirical Bayes theory studies random success rates~\citep{robbins1964decision,skibinsky1968minimax} and convergence to oracle risk for two actions~\citep{johns1971convergence}. The closest setting compares a binomial population with a standard or control~\citep{gupta1986empirical}. Given counts $X_i,Y_i$ in two successive blocks of $n$ trials, \citet[Secs.~2--3, Eqs.~(3.1)--(3.3)]{gupta1984empirical} estimate each gain by averaging $\ind\{X_i=k\}(Y_i/n-p)$ as the number of tasks grows. We let $n$ grow and charge for both blocks. \Cref{thm:cell-wise} quantifies the cost of using only exact matches to $k$.\par\endgroup

\paragraph{Learning the population.}
Recovering the mixing law~\citep{tian2017learning,vinayak2019maximum} or a smooth density from records of varying depths~\citep{lee2026minimax} asks for more information than a single decision. Work on Gaussian and Poisson mixtures studies estimation regret and posterior functionals~\citep{polyanskiy2021sharp,kang2026function}. \citet[Thms.~4.2 and~4.8]{li2026recalibrating} analyze identification regret under Brier loss. Their constant-map case shares our binomial observation model. Here even an inaccurate estimate can give the right sign.

\paragraph{Allocating trials.}
Trials can estimate the share of coins above a threshold~\citep{lee2021uncertainty}, classify arms~\citep{locatelli2016optimal} or select a quota of units~\citep{coey2025selection}. Treatment choice against a standard~\citep{tetenov2012statistical} can also draw on earlier studies~\citep{you2026experiments}. For finite mixtures of linear regressions, \citet{kong2020robust,kong2020mixed} show how more tasks can offset fewer samples per task. We ask how deep records must be to attain a target regret at optimal cost under arbitrary Bernoulli mixtures.

\paragraph{Repeated model evaluations.}
Predicting $\mathrm{pass}@N$~\citep{chen2021code,kazdan2026efficient} concerns the probability of at least one success. \citet[Thms.~2 and~4]{zhang2026statistical} study this population quantity under depth and sample constraints. We learn when to switch after observing a new task, for example when deciding whether to reuse a skill~\citep{guo2026skillapt}. This training cost is distinct from the cost of allocating compute at test time~\citep{snell2025scaling} or executing a retrieval policy in parallel~\citep{lin2026compiling}.

%% file: sections/03_main_results.tex
\section{The precision transition}
\label{sec:main-results}
The maximum conditional standard deviation of $K/n$ is $1/(2\sqrt n)$. At this scale the training histories suffice (\cref{tab:transition}). Below it we distinguish the depth a design \emph{allows} (\cref{thm:linear-depth}) from the retests a learner \emph{buys} (\cref{thm:early-stopping}). Lean~4 verifies all 16 numbered results and the comparison in \cref{fig:depth} (\cref{app:lean}).

\ifarxiv\begin{table}[!ht]
\centering\caption{\textbf{When do we need longer records?} The first two rows give sufficient designs at the sampling noise scale. Below that scale, a sublinear retest allowance makes the cost grow faster than $\eps^{-2}$ even if all retests are free. Costs take the worst case over populations and public fallbacks, with $a,c\in(0,1]$ fixed.}
\label{tab:transition}
\phasechart
\end{table}\fi
\subsection{Learning without extra trials}
\label{sec:zero-retest}
\begin{proposition}[No training]
\label{prop:plugin}
For every $n\ge1$, the rule $a_0(K)=\ind\{K/n>p\}$ needs no training tasks and satisfies
\[
 \sup_{p\in[0,1]}\sup_G\Reg_G(a_0)\le\frac{1}{4\sqrt n}.
\]
\end{proposition}
\begin{proof}
Even an oracle observing $q$ can gain only $d=|q-p|$ on a wrong choice. For $d>0$, let $v=q(1-q)/n$. Cantelli's inequality bounds conditional loss by
\[
 d\,\Prb_q(\text{wrong choice})\le\frac{dv}{v+d^2}
 \le\frac{\sqrt v}{2}\le\frac1{4\sqrt n}.
\]
At $d=0$ both choices have the same value.
\end{proof}

To see that the rate is sharp for this rule, take $p=1/2$ and let every task have rate $q=1/2+1/(2\sqrt n)$. Although the oracle always continues, the empirical rule switches with probability tending to $\Phi(-1)$ by the central limit theorem, where $\Phi$ is the standard normal cdf. Its regret is therefore of order $1/\sqrt n$.

To reach a smaller fixed multiple, hold out $r$ trials per training record to score decisions. The rule uses $m=n-r$ trials at deployment while the oracle sees all $n$.

\begin{lemma}[Value of the withheld trials]
\label{lem:truncation}
After $j$ trials the oracle's expected gain over always using the fallback is
\[
 \Vopt_j=\E_G\!\left[\big(\E_G[q-p\mid K_j]\big)_+\right].
\]
For $m,r\ge1$ and $m+r=n$,
\begin{equation}
0\le\Vopt_n-\Vopt_m\le\sqrt{\frac{r}{8m(m+1)}}.
\label{eq:truncation}
\end{equation}
\end{lemma}

Withholding the last quarter of a record costs the oracle at most $1/\sqrt{18n}$. To reach a smaller target $a/\sqrt n$, we can reserve a small multiple of $a^2 n$ trials, since the bound in \eqref{eq:truncation} scales as $\sqrt r/n$ for $r\le n/2$.

This leaves fewer trials for estimating the gain from continuing. Conditional on $q$, their average has standard deviation at most $1/(2\sqrt r)$. Pooling these estimates across independent tasks offsets the loss of precision on each task.

\begin{theorem}[No additional trials]
\label{thm:zero-retest}
Fix $0<a\le1$ and $\eps=a/\sqrt n$. For $n\ge32/a^2$, a learner with $N=\lceil(128/a^2)^2\rceil$ training histories of length $n$ and $\ell=0$ attains $\sup_G\Reg_G\le\eps$ for every public $p$. Its cost is $O(a^{-4}n)=O_a(\eps^{-2})$.
\end{theorem}
For fixed $a$ this requires only a constant number of tasks. If $a$ shrinks, the cost multiplier grows as $a^{-2}$. Could a different learner keep it bounded by adding $o(n)$ trials?

\subsection{The linear depth requirement}
\label{sec:linear-depth}
\begin{leadresult}
\begin{theorem}[Critical retest depth]
\label{thm:linear-depth}
Let $n\to\infty$, $1\le\ell=\ell_n\le n$ and $\eps=\eps_n>0$ with $\eps\sqrt n\to0$. The following conditions are equivalent.
\begin{enumerate}
\item \key{Full cost, any fallback.} For some constant $D$, eventually there is a sample size $N$ with $(n+\ell)N\le D/\eps^2$ such that, for each public $p\in[0,1]$, a learner using these full records attains $\sup_G\Reg_G\le\eps$.
\item \key{Initial cost only, fair fallback.} At $p=1/2$ the same guarantee holds for some $D$ when all $n+\ell$ trials are visible but only $nN\le D/\eps^2$ is charged.
\item \key{Linear allowance.} $\liminf_{n\to\infty}\ell_n/n>0$.
\end{enumerate}
For $p=1/2$ and $0<\eps\le1/64$ any successful learner on full records also satisfies
\[
 ((n+\ell)N+n)\eps^2>1/16384.
\]
\end{theorem}
\end{leadresult}
\noindent At linear depth, optimal cost is $\Theta(\eps^{-2})$. Even free retests at $p=1/2$ cannot compensate for a sublinear cap (condition 2), so $\ell=0$ fails as well. At $p\in\{0,1\}$ a constant action suffices.

\paragraph{The gap in \cref{fig:depth}.}
Fix $p=1/2$. Write $R_{\rm short}$ and $R_{\rm long}$ for minimax regret with $2n$ records of length $n+\ell$ and $n$ records of length $2n$, respectively. For $1\le\ell=o(n)$,
\[
 n R_{\rm short}\longrightarrow\infty,\qquad
 n R_{\rm long}=\Theta(1).
\]
Indeed, if $nR_{\rm short}$ stayed bounded on a subsequence, some fixed $b$ would give regret at most $b/n$ there. With $N=2n$ this satisfies condition 2 since $nN(b/n)^2=2b^2$, contradicting condition 3 on that subsequence. For long records, Proposition~\ref{prop:screen} with $m=\lfloor n/3\rfloor$ and $\ell=n$ gives the upper bound. The finite inequality above gives the lower bound.

\ificml\begin{figure*}[t]
\centering
\includegraphics[width=\linewidth]{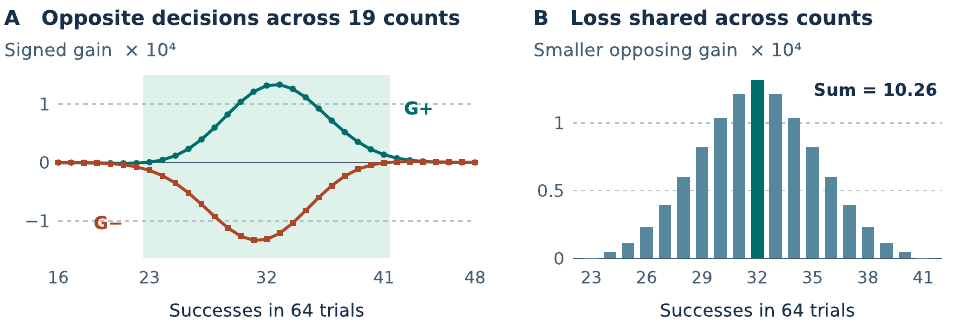}
\caption{\textbf{One test governs 19 decisions.} At $p=1/2$ the reflected populations favor opposite actions at counts 23 through 41 (shaded). For this pair, the 19 smaller opposing gains in panel B sum to $7.78$ times the gain at $k=32$ alone. Both panels show exact binomial sums scaled by $10^4$.}
\label{fig:witness}
\end{figure*}\fi
\subsection{How much training goes to retests?}
\label{sec:early-stopping}
An adaptive learner could reserve long records for a few difficult tasks. After every draw it may open, abandon or revisit a task, paying for each trial it takes, including on discarded tasks. With $\tau_i\le T$ trials on task $i$ and a common cap $T\ge n$, define
\[
 C=\sup_G\E_G\sum_i\tau_i,\qquad
 B=\sup_G\E_G\sum_i(\tau_i-n)_+ .
\]
Here $C$ counts all trials and $B$ counts only those past trial $n$, with each expectation maximized separately. Allowing $T$ to exceed $2n$ lets the learner concentrate its retests on fewer tasks. Even learning their rates exactly leaves uncertainty about how common they are (\cref{app:breadth}).

\ifarxiv\Needspace{10\baselineskip}\fi
\begin{theorem}[Actual spending on longer records]
\label{thm:early-stopping}
Fix $p=1/2$ and $D>0$. There exist $\delta,\kappa>0$ depending only on $D$. For $n\delta\ge1$, $0<\eps\sqrt n\le\delta$ and any integer cap $T\ge n$, every learner with $\tau_i\le T$ almost surely for all $i$, $\sup_G\Reg_G\le\eps$ and $C\le D/\eps^2$ satisfies
\begin{equation}
 \eps^2 B\ge \exp(-\kappa T/n).
 \label{eq:actual-deep-spend}
\end{equation}
\end{theorem}
For $T\le Mn$ with $M$ fixed, the bound $\eps^2 B\ge e^{-\kappa M}>0$ forces a positive share of the budget into retests. On some populations the learner must take $\Omega(1/(n\eps^2))$ tasks past $(1+c)n$ trials in expectation for some $c>0$ (\cref{app:early-stopping}).

For example, at $\eps=1/n$ and $C\le Dn^2$, cutting retest spending to $B\le n^2/\log n$ requires $\kappa T/n\ge\log\log n$ by \eqref{eq:actual-deep-spend}, even with early stopping.

\subsection{The cost of learning separate decisions}
\label{sec:extensions}
\paragraph{An unknown alternative.}
When both rates vary by task, we allow any joint law for $(q_0,q_1)$, extending the independent priors of \citet[Sec.~2]{gupta1984empirical}. Given the pair, trials are independent. Training may sample either arm adaptively without a depth cap, while the learner and oracle see $n$ target trials per arm.

\begin{theorem}[Two unknown arms]
\label{thm:two-arm}
With worst-case expected training budget $C$, the minimax regret over joint laws satisfies
\[
 \Reg_2^\star(n,C)\asymp (n+C/\sqrt n)^{-1/2}.
\]
At $\eps\sqrt n\to0$ the cost is $\Theta(\sqrt n/\eps^2)$. A fixed design attains this rate by averaging over splits of each arm's record (\cref{app:pair}).
\end{theorem}

The lower bound encodes $\Theta(\sqrt n)$ difficulty levels, each with an independent choice of the better arm (\cref{app:extensions}).

\paragraph{Using only exact matches.}
With a known fallback, what if each decision uses just one cell of the estimator in \citet[Sec.~3]{gupta1984empirical}?

\begin{theorem}[Exact count matching]
\label{thm:cell-wise}
Fix $p=1/2$, $n\ge5$. Each of $N$ training tasks supplies two independent size-$n$ counts $X_i,Y_i$ conditional on $q_i$. Given target count $k$, a learner sees $Y_i$ if $X_i=k$ and a missing value otherwise. Its worst-case regret is at least
\[
 1\big/\big(8\sqrt{6n+48N\sqrt n}\big).
\]
\end{theorem}
The restriction allows arbitrary tie breaking and randomization. Pooling counts to fit one threshold instead gives $O(1/\sqrt{nN})$ for the same two-block design.

%% file: sections/04_proof_overview.tex
\ifarxiv\begin{figure*}[t]
\centering
\includegraphics[width=\linewidth]{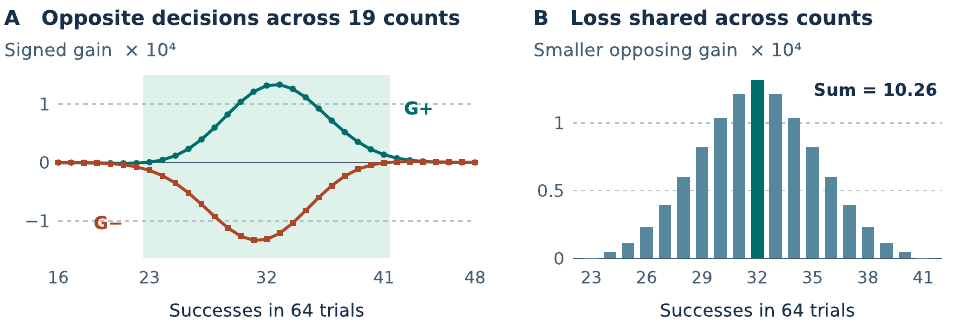}
\caption{\textbf{One test governs 19 decisions.} At $p=1/2$ the reflected populations favor opposite actions at counts 23 through 41 (shaded). For this pair, the 19 smaller opposing gains in panel B sum to $7.78$ times the gain at $k=32$ alone. Both panels show exact binomial sums scaled by $10^4$.}
\label{fig:witness}
\end{figure*}\fi
\ifarxiv\Needspace{7\baselineskip}\fi
\section{Why depth matters}
\label{sec:proof-overview}
\subsection{Learning from a split history}
A training outcome can help choose an action or tell us how that action would have fared. To use the last $r$ outcomes as labels, we must decide from the first $m$ alone. The cost depends on how uncertain $q$ remains after that prefix $X$ and how well $X$ predicts the withheld outcomes. With $\mu=\E[q\mid X]$ and the Laplace predictor $\tilde q=(K_m+1)/(m+2)$, the two factors satisfy
\[
 \begin{aligned}
 \E(q-\mu)^2&\le 1/(4m),\\
 \E\,\KL(\Bern(q)\|\Bern(\tilde q))&\le1/(m+1).
 \end{aligned}
\]
Combining Pinsker's inequality with Cauchy--Schwarz gives \eqref{eq:truncation}. For $r=\lfloor a^2n/16\rfloor$, ignoring these outcomes at deployment costs a small fraction of $a/\sqrt n$, while in training they supply a fresh estimate of the gain from continuing. Once we sort records by count, comparing every threshold reduces to bounding a maximum of partial sums (\cref{app:zero-retest}).

\subsection{A lower bound across many counts}
\label{sec:many-counts}
For two populations with identical length-$n$ history laws, $\sum_k|g_k^+-g_k^-|\le 2^{-n}$ (\cref{app:match}). To reach the $1/n$ scale we allow a small discrepancy between training laws. How can a discrepancy too small to detect still matter for action?

In \cref{fig:witness}, the preferred action reverses at 19 consecutive counts. Each mistake costs little, but a learner must use the \emph{same} training sample at every count. A single test therefore bounds the sum of the losses. At $n=64$ and $\ell=4$, this bound exceeds what \emph{any} population pair can yield at a single count in the same normalized metric (\cref{app:linear}). We exploit this accumulation on growing intervals.

\paragraph{From decisions to a score.}
Suppose $\eps\sqrt n\to0$, $\ell=o(n)$ and $Nn\eps^2=O(1)$. Let $W_j$ be the sum of $j$ outcomes coded as signs. Large opposing gains on $|W_n|\le\sqrt n/d$ force a low-regret learner to distinguish a mixture from its reflection about $1/2$. Following \citet{polyanskiy2026dual}, we use convex separation to assign a score to each possible training record. The score must have bounded second moment under fair tosses, while the gains at the band edges constrain how far its mean shifts under each reversal of bias. Positive mixtures keep both hypotheses valid at $\eps=1/n$.

\paragraph{One score, two axes.}
Write $q=(1+\tanh\theta)/2$. For a training record with sum $W$, opposite biases give weights proportional to $e^{\pm\theta W}$. Pairing the score with $e^{\theta W}-e^{-\theta W}$ gives an odd entire function. On the real axis, decision gains constrain its values. At $\theta=iy$, the same difference becomes $2i\sin(yW)$, probing the score at frequency $y$.

First fix the scaled half-width $1/d$ and let $n\to\infty$ with $\theta=dx/\sqrt n$. Since $d^2\ell/n\to0$, the retest block contributes a factor tending to one. Any subsequential limit $G_d$ satisfies
\[
 \tfrac x2 e^{-x}\le G_d(x)\le\tfrac x2 e^x,\qquad x\ge0.
\]
Thus $G_d(1)\ge1/(2e)$ for every $d$. A Phragm\'en--Lindel\"of argument on sectors gives bounds uniform in $d$ on compact sets, allowing a second subsequential limit as $d\to\infty$.

\paragraph{Why the score cannot exist.}
In this order of limits, the exponentials at distinct frequencies become orthogonal under the fair walk. The score's second moment then limits the sum of $s$ responses to $O(\sqrt s)$. Yet near any nonzero value on the imaginary axis, continuity lets us pick $s$ frequencies whose responses sum to order $s$. The limit thus vanishes on that axis and, by analyticity, everywhere, contradicting the bound at $1$ (\cref{app:linear,app:lean}).

\paragraph{The price of a shorter record.}
At exponential precision, we can separate the costs of resolving one count and an interval. For $p=1/2$ and $1\le\ell\le n$, \cref{thm:depth-penalty} gives the optimal cost even with early stopping,
\[
\eps^2 C^\star\asymp
\max\left\{\frac{\sqrt n}{\ell^{3/2}},\,
\min\left\{\sqrt{\log n},\left(\frac n\ell\right)^{1/4}\right\}\right\}.
\]
\par\smallskip
\noindent\begin{tabular*}{\linewidth}{@{}l@{\extracolsep{\fill}}rrrr@{}}
\toprule
\multicolumn{5}{@{}l}{\textbf{Exponential precision}\quad $p=1/2$,\quad $\log(1/(\eps\sqrt n))\asymp n$}\\
\midrule
Extra depth $\ell$ & $1$ & $n^{1/3}$ & $n/\log n$ & $n$\\
$\eps^2 C^\star$ & $\sqrt n$ & $\sqrt{\log n}$ & $(\log n)^{1/4}$ & $1$\\
\bottomrule
\end{tabular*}
\par\smallskip
At $\ell\asymp n^{1/3}$ the single-count penalty is constant, yet the interval costs $\sqrt{\log n}$. For $\eps=1/n$, \cref{thm:linear-depth,thm:early-stopping} still imply $\eps^2 C^\star\to\infty$ at $\ell=o(n)$ but leave the rate unspecified.

\subsection{Choosing the tasks to retest}
\label{sec:screen}
One new trial estimates $q$ without bias. Averaging $\ell$ new trials reduces the conditional variance from $q(1-q)$ to $q(1-q)/\ell$. To spend these trials where the decision is uncertain, take three independent batches of $m$ training tasks. On each task let $A=K/n-p$ be the observed advantage. A fresh block of $\ell$ trials, if collected, gives $Y'=Z/\ell-p$ where $Z$ counts successes. Set
\[
 r^2=\frac{1/n+1/\ell}{4m},\qquad
 w=\sqrt{\frac{(\log m-1)_+}{4n}}.
\]
\begin{proposition}[Screening before retesting]
\label{prop:screen}
Collect the extra block only if $|A|\le w$. In each batch maximize
\[
 \sum_{i:\,|A_i|\le w}Y'_i\ind\{K_i\ge j\}
\]
over $j=0,\ldots,n+1$. On a new task outside the band, continue exactly when $A>0$. Inside, use the median of the three fitted thresholds. This rule has regret at most $768r$ and expected cost
\[
 3m\big[n+\ell\,\Prb_G(|K/n-p|\le w)\big].
\]
\end{proposition}
The screen uses only $A$, so skipped tasks incur no retest cost. Hoeffding's inequality controls errors outside the band. Inside, $\Var(Y'\mid K)$ and $(\E[Y'\mid K]-A)^2$ sum in expectation to at most $mr^2$ by \eqref{variances} in \cref{app:fit}. Taking the median of three fits then improves the regret tail at $b$ from $O(r/b)$ to an integrable $O((r/b)^2)$ (\cref{app:screen}). Both this screen and the wider band $mr$ used for \cref{thm:linear-depth} are verified in Lean.

If $G$ has density bounded by $M_0$, each count has mass at most $M_0/(n+1)$. The expected fraction retested is then at most $M_0(2nw+1)/(n+1)$, which vanishes for $\log m=o(n)$.

\subsection{Why early exits cannot remove the worst case}
Stopping a fair coin at the first failure or trial $n$ takes fewer than two draws on average. To capture such savings, we bound information by expected record length, conditioning on the other tasks to handle interleaving.

With a linear cap, $\eps^2 B\to0$ would make retests negligible. As in \cref{sec:many-counts}, the remaining records constrain an entire function whose slope at zero stays positive, yet Plancherel forces its energy on the imaginary axis to vanish. For growing caps, a fourth moment bound gives the exponential factor in \eqref{eq:actual-deep-spend}. \Cref{app:early-stopping} takes a Gaussian limit, while Lean works with finite experiments (\cref{app:lean}).

%% file: sections/05_empirical.tex
\section{What a fixed budget buys}
\label{sec:empirical}
We measure how depth changes regret on two controlled populations, then ask how much room a simple rule leaves for improvement on archived tasks.

\subsection{Two populations with opposite decisions}
\label{sec:syn}
\begin{figure}[!ht]
\centering
\ificml\includegraphics[width=\linewidth]{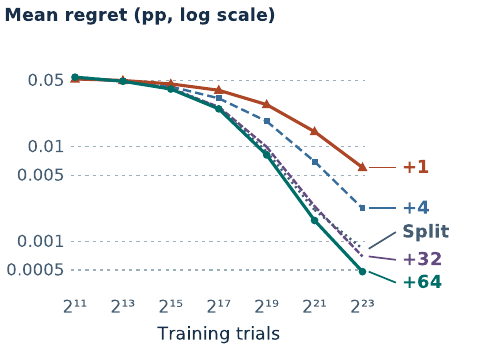}\fi
\caption{\textbf{The cost of shallow records.} Each point averages 4,096 fits per population. Labels give extra trials $\ell$, while Split averages all 32/32 partitions. At $2^{13}$ trials, regrets span 0.048--0.050 percentage points. At $2^{23}$, $+1$ and $+64$ incur $0.00603$ and $0.00048$ points, respectively. For $\ell=n$, the safeguard in \cref{app:estimator} removes a $1/N$ term from the risk bound and leaves the entire $+64$ curve unchanged (\cref{app:synthetic}).}
\label{fig:synthetic}
\end{figure}
\ificml\begin{figure*}[!t]
\centering\includegraphics[width=\linewidth]{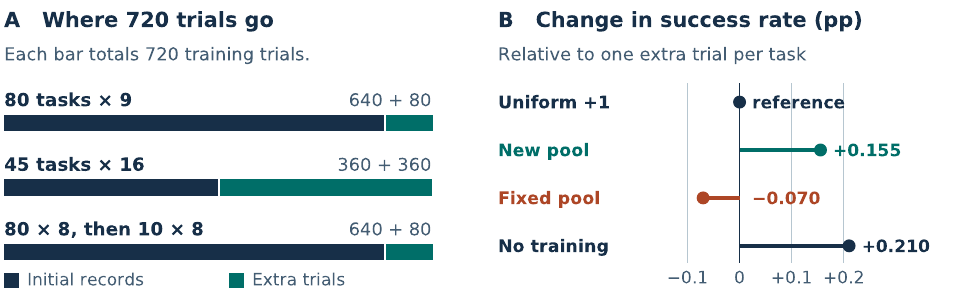}
\caption{\textbf{How far 720 trials go depends on what we have already bought.} Starting from scratch, we can take 45 tasks to depth 16. Once we have paid for 80 histories of length eight, only ten can reach 16. Panel B compares held-out success on MATH500 with adding one trial to each of the 80 histories. The corrected estimate uses all 80, while the empirical rule requires no training.}
\label{fig:allocation}
\end{figure*}\fi

\ificml\begin{figure*}[t]
\centering\includegraphics[width=\linewidth]{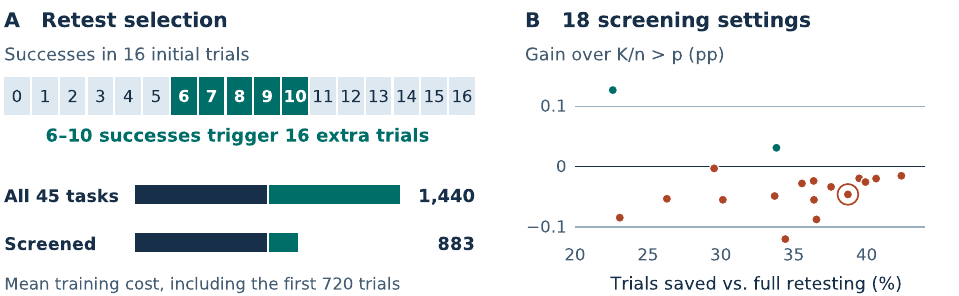}
\caption{\textbf{Screening saves trials by concentrating retests near the cutoff.} The left panel shows the qualifying counts and the mean cost for 45 tasks at $n=16$ and $p=1/2$. On the right, each point compares the cost of screening with full retesting and its success rate with $K/n>p$. The circle marks the setting on the left.}
\label{fig:screen}
\end{figure*}\fi
For each population in \cref{fig:witness}, we fit a threshold by averaging over splits within each of $N=\lfloor C/(64+\ell)\rfloor$ records ($n=64$, $p=1/2$). With $2^{23}$ trials, the $+1$ design covers nearly twice as many tasks as $+64$ yet incurs $12.6$ times the mean regret (\cref{fig:synthetic}).

\subsection{A budget of 720 trials on MATH500}
\label{sec:exp-math500}
We replay 100 Llama 3.1 8B Instruct outcomes per problem~\citep{saadfalcon2025weaver,hazy2025math500}. We set $n=8$ and use a hypothetical fallback at $p=1/2$. For~each~of~five held-out folds, we train each design 2,000 times on samples from the other 400 problems (\cref{app:experiments}).

\ifarxiv\begin{figure*}[!ht]
\centering\includegraphics[width=\linewidth]{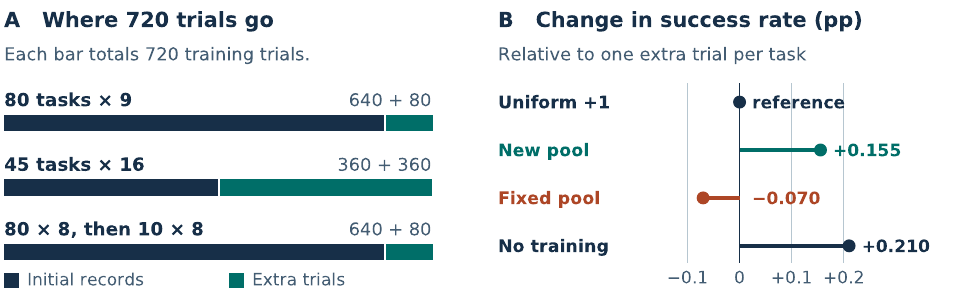}
\caption{\textbf{How far 720 trials go depends on what we have already bought.} Starting from scratch, we can take 45 tasks to depth 16. Once we have paid for 80 histories of length eight, only ten can reach 16. Panel B compares held-out success on MATH500 with adding one trial to each of the 80 histories. The corrected estimate uses all 80, while the empirical rule requires no training.}
\label{fig:allocation}
\end{figure*}\fi
\paragraph{Choosing the training pool.}
At 720 trials (\cref{fig:allocation}), $45\times16$ beats $80\times9$ in all five folds. The average gain is $0.155$ percentage points (paired 95\% interval $[0.141,0.170]$, varying held-out problems at fixed fits). When we also resample training tasks and refit both designs, the central 95\% of differences span $[0.141,0.173]$ points (\cref{app:pooled}). At 2,880 trials the gain narrows to $0.028$ points (\cref{tab:math500-alloc}).

If we have already spent $80\times8$ trials, the remaining 80 can take just ten problems to depth 16. Fitting on those ten alone costs 0.571 points relative to giving every problem one more trial. We can instead score each threshold on all 80 initial histories and use the ten longer records to correct that score. The loss falls to 0.070 points.

\paragraph{How much room is there to improve?}
Ties occur in 8.69\% of eight-trial histories on pooled MATH500. The next attempt then succeeds 49.27\% of the time, so continuing on ties costs $0.063$ points. We compute the archive analogue of \eqref{eq:one-extra-id}, weighting each problem by its probability of producing count $k$. The gain is negative for $k\le4$ and positive for $k\ge5$. Thus $K\ge5$ is the best common count rule on this archive (\cref{app:pooled}).

This untrained rule gains $0.210$ points over $80\times9$. The $45\times16$ design closes 74\% of that gap, finishing $0.055$ points below $K\ge5$ (95\% interval $[-0.119,+0.010]$, \cref{tab:math500-alloc}).

\ifarxiv\begin{figure*}[t]
\centering\includegraphics[width=\linewidth]{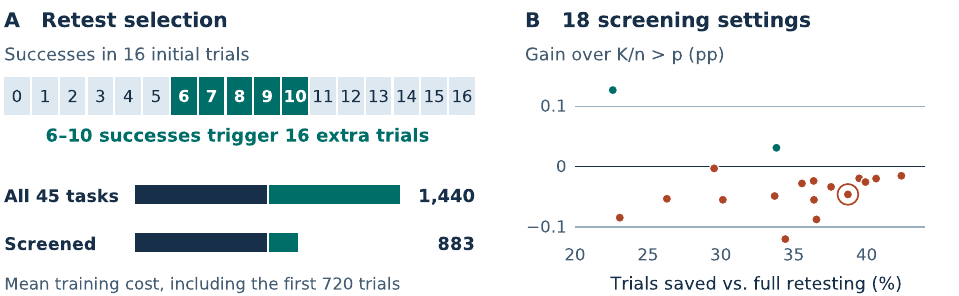}
\caption{\textbf{Screening saves trials by concentrating retests near the cutoff.} The left panel shows the qualifying counts and the mean cost for 45 tasks at $n=16$ and $p=1/2$. On the right, each point compares the cost of screening with full retesting and its success rate with $K/n>p$. The circle marks the setting on the left.}
\label{fig:screen}
\end{figure*}\fi

Pooling masks an important difference. Continuing on ties gains $0.37$ points on levels 1--2 and loses $0.34$ on level 5. In a separate eight-fold replay, $45\times16$ beats $80\times9$ in all four difficulty groups. On levels 1--2 it leads $K\ge5$ by $0.211$ points (95\% interval $[-0.057,0.478]$) yet trails $K\ge4$ by $0.161$. Only ties distinguish the two rules (\cref{tab:ties,tab:pairedlevels}).

\subsection{Screening on the initial record}
To isolate the effect of screening, we fix the split between history and evaluation for both three-batch learners and vary which tasks receive a second block (Proposition~\ref{prop:screen}).

On MATH500 with $n=\ell=16$, $p=1/2$ and $m=15$, counts 6 through 10 qualify for retesting. Only 22.6\% of tasks fall in this band, bringing mean cost down from 1,440 trials to 883 including initial histories. Estimated success rises by $0.014$ points over full retesting and falls $0.046$ points short of the empirical rule.

Across 18 settings, screening saves 22.6--42.4\% of training trials (\cref{fig:screen}). Estimated success matches full retesting in five settings and rises by up to $0.027$ points in the other thirteen (\cref{tab:screen}).

The choice on ties matters even without difficulty labels. At $n=8$, $p=1/4$ and $N=180$, estimated success with screening is $0.127$ points above $K\ge3$ and $0.125$ below $K\ge2$. The two empirical rules differ only at two successes (\cref{app:replay-screen}).

\subsection{When difficulty affects both strategies}
\label{sec:exp-skillsbench}
When both success rates vary by task (\cref{thm:two-arm}), two failures with a skill may signal a hard task for either strategy. We compare two ways to spend two observations across 9,396 SkillsBench runs (87 tasks, 18 configurations, three trials per arm)~\citep{li2026skillsbench,skillsregistry2026}.

\begin{figure}[!ht]
\centering
\ificml
\includegraphics[width=\linewidth]{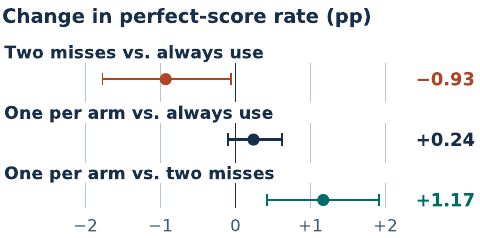}
\fi
\caption{\textbf{Two observations per decision on SkillsBench.} Each point gives a mean difference in perfect-score rates. The 95\% bootstrap intervals resample whole tasks, keeping all conditions and configurations for each of the 87 tasks together.}
\label{fig:skills}
\end{figure}
Disabling the skill after two misses lowers the perfect-score rate by 0.93 points relative to always using it (95\% interval $[-1.77,-0.06]$). The two misses select difficult tasks, where the control succeeds only 8.52\% of the time, well below its global rate of 31.23\%. On those same tasks, the skill succeeds in 10.69\% of held-out runs. Using the global control rate here would reverse the comparison.

Observing each alternative once lets us switch when the control succeeds and the skill fails. The gain is 1.17 points over the two-miss rule (95\% interval $[0.42,1.92]$) and 0.24 points over always using the skill ($[-0.10,+0.62]$, \cref{fig:skills}).

The paired rule switches less often (6.8\% versus 42.8\%). We randomly retain about one in six two-miss switches to equalize the expected rates. Paired observation still leads by 0.39 points (95\% interval $[0.07,0.72]$, \cref{tab:skills}).

%% file: sections/06_discussion.tex
\section{Implications for experiment design}
\label{sec:discussion}
\paragraph{Planning for deep records.}
With a $2n$ cap and $p=1/2$, a uniform $O(1/n)$ regret guarantee at cost $O(n^2)$ requires taking $\Omega(n)$ tasks past $(1+c)n$ trials in expectation on some populations ($c>0$, \cref{thm:early-stopping}).

If $G$ has density bounded by $M_0$, the empirical rule alone incurs at most $M_0/(2n)$ regret (\cref{app:screen}). The screen in Proposition~\ref{prop:screen} with $\ell=n$, $m=\lfloor n/3\rfloor$ retests only $O(\sqrt{n\log n})$ tasks in expectation on this class while retaining the uniform guarantee.

\paragraph{A shared fallback.}
If all tasks share an unknown $p$, estimate it with $s$ independent fallback trials. Since decision regret is 1-Lipschitz in $p$ for a fixed rule, using the sample mean adds at most $1/(2\sqrt{s})$ to the bound (\cref{app:screen}). This preserves the $O(\eps^{-2})$ cost at linear depth. The $\sqrt n$ penalty in \cref{thm:two-arm} arises when both rates can vary by task.

\paragraph{When training pays.}
Following \citet[Sec.~8.1]{lin2026value}, let $\Delta$ be the gain over the best available rule and $d$ the extra cost per decision in the same units. Over $H$ deployments, training for $C$ trials at unit cost $c$ pays when
\[
 H(\Delta-d)>Cc.
\]
On pooled MATH500 at $p=1/2$, $45\times16$ beats $80\times9$ but trails the empirical rule and, in the eight-fold replay, a beta-binomial fit (\cref{tab:pairedlevels}). Measuring $\Delta$ against $80\times9$ alone would overstate the return.

Precision determines the depth needed for a uniform guarantee. The population determines how often we use that depth and whether training pays.

%% file: sections/07_disclosures.tex
\section*{AI Disclosure Statement}
We used AI tools for Lean~4 formalization, auxiliary scripts, and manuscript polishing.
We verified all proofs with Lean's kernel, audited the code and replays, and take full responsibility for the paper and supplement.

\section*{Impact Statement}
Screening can reduce the cost of evaluation, but a rule that withdraws assistance after repeated failures may disproportionately affect hard tasks. Evaluating both alternatives on the tasks where the decision changes helps reveal that cost.

%% file: sections/appendix/A_zero_retest.tex
\section{Learning with a split history}
\label{app:zero-retest}

\subsection{Information lost by truncating a record}
\begin{proof}
Let $X \in \{0,1\}^m$ and $Z \in \{0,1\}^r$ denote the first $m$ and last $r$ conditionally i.i.d.\ $\Bern(q)$ trials ($n = m+r$), with $K_m = \sum_{j=1}^m X_j$, $\mu = \E_G[q \mid X]$, and Laplace predictor $\tilde{q} = (K_m + 1)/(m + 2) \in (0,1)$.
Let $f(X,Z) \in [0,1]$ attain $\Vopt_n = \E_G[(q-p)f(X,Z)]$.
Since $\bar{f}(X) = \E_G[f(X,Z) \mid X] \in [0,1]$ is admissible given $X$ alone, $\Vopt_m \ge \E_G[(q-p)\bar{f}(X)] = \E_G[(\mu-p)f(X,Z)]$, whence
\[
  0 \;\le\; \Vopt_n - \Vopt_m \;\le\; \E_G[(q - \mu)f(X,Z)].
\]
Let $P_u = \Bern(u)^{\otimes r}$. Conditioning on $(q, X)$ and subtracting $\E_{Z \sim P_{\tilde{q}}}[f(X,Z)]$ (which is $\sigma(X)$-measurable and hence orthogonal to $q - \mu$) gives
\begin{align*}
  \Vopt_n - \Vopt_m
  &\le \E_G\!\left[(q - \mu)\big(\E_{P_q}[f(X,Z)] - \E_{P_{\tilde{q}}}[f(X,Z)]\big)\right] \\
  &\le \E_G\!\left[|q - \mu|\,\TV(P_q, P_{\tilde{q}})\right]
   \le \sqrt{\E_G[(q-\mu)^2]}\,\sqrt{\tfrac{r}{2}\,\E_G[\KL(q \,\|\, \tilde{q})]},
\end{align*}
by Cauchy--Schwarz, Pinsker's inequality, and tensorization of KL divergence.
Because $\mu = \E_G[q \mid X]$ minimizes mean squared error, $\E_G[(q-\mu)^2] \le \E_G[(q - K_m/m)^2] \le 1/(4m)$.
For any $q \in (0,1)$, $\log x \le x - 1$ yields $\KL(q \| u) \le q^2/u + (1-q)^2/(1-u) - 1$.
Applying the binomial identity $\E_q[(K_m+1)^{-1}] = (1-(1-q)^{m+1})/((m+1)q)$ to both $K_m$ and $m - K_m$ gives
\[
  \E_q[\KL(q \,\|\, \tilde{q})]
  \;\le\; \frac{m+2}{m+1}\big(q(1-(1-q)^{m+1}) + (1-q)(1-q^{m+1})\big) - 1
  \;\le\; \frac{1}{m+1}.
\]
At the endpoints $q \in \{0,1\}$, $\KL(q\|\tilde{q}) = \log\frac{m+2}{m+1} \le \frac{1}{m+1}$ holds directly.
Combining the two factors gives $\Vopt_n - \Vopt_m \le \sqrt{r/(8m(m+1))}$.
\end{proof}

\subsection{Fitting a rule without additional trials}
\begin{proof}
Fix $a \in (0,1]$ and $n \ge 32/a^2$. Set $r = \lfloor a^2 n/16 \rfloor$, $m = n - r$, $L = 1/a$, and $N = \lceil (128/a^2)^2 \rceil$.
Then $r \ge a^2 n/32 \ge 1$ and $m \ge 15n/16$.
Each of the $N$ training tasks uses only its $n$ trials, split into $m$ history trials ($x_i = K_{i,m}/m$) and $r$ held-out trials ($Y_i = K_{i,r}/r$).
Outside the active band $I = \{x : |x - p| \le L/\sqrt{m}\}$, the learner outputs $\ind\{x > p\}$.
Inside $I$, define $Z_i = (Y_i - p)\ind\{x_i \in I\}$ and choose $\hat{s}$ maximizing the empirical mean $\frac{1}{N}\sum_{i=1}^N Z_i \ind\{x_i \ge s\}$ (including all-accept and all-reject on $I$).
At deployment the rule uses the first $m$ of the target's $n$ trials. By exchangeability these have the same law as a uniform $m$-subset drawn independently of the outcomes.

\begin{enumerate}
  \item \emph{Truncation loss.} By Lemma~\ref{lem:truncation}, $\Vopt_n - \Vopt_m \le \sqrt{\frac{a^2 n/16}{8(15n/16)^2}} = \frac{\sqrt{2}}{15}\frac{a}{\sqrt{n}} < 0.095\frac{a}{\sqrt{n}}$.
  \item \emph{Outside-$I$ error.} Whenever $x \notin I$ and $\ind\{x > p\} \neq \ind\{q > p\}$, $p$ lies between $x$ and $q$, so $|q - p| \le |q - x|$ and $|q - x| \ge L/\sqrt{m}$. Hence $\E[|q-p|\ind\{\text{wrong outside }I\}] \le \frac{\sqrt{m}}{L}\E[(q-x)^2] \le \frac{1}{4L\sqrt{m}} \le \frac{a}{\sqrt{15n}} < 0.259\frac{a}{\sqrt{n}}$.
  \item \emph{Inside-$I$ empirical excess risk.} Writing $Y - p = (x-p) + (Y-q) + (q-x)$ and using conditional orthogonality of $Y-q$ and $q-x$ given $q$,
  \[
    \|Z\|_2 \;\le\; \frac{L}{\sqrt{m}} + \sqrt{\frac{1}{4r} + \frac{1}{4m}} \;\le\; \frac{4}{a\sqrt{n}}.
  \]
  By symmetrization with independent fair signs $\sigma_1,\ldots,\sigma_N \in \{\pm 1\}$, grouping identical discrete counts $S_k = \sum_{i: x_i = k/m} \sigma_i Z_i$ yields conditionally independent zero-mean increments given $\{(x_i, Z_i)\}$.
  Applying Doob's $L^2$ maximal inequality to the partial sums $\sum_{k \ge s} S_k$ gives $\E\sup_s |(\Prob_N - \Prob) Z\ind\{x \ge s\}| \le 4\|Z\|_2/\sqrt{N}$, so the inside-$I$ ERM excess risk is at most $8\|Z\|_2/\sqrt{N} \le \frac{32}{128}\frac{a}{\sqrt{n}} = 0.25\frac{a}{\sqrt{n}}$.
\end{enumerate}
The sum is less than $0.61a/\sqrt n$ and the cost is $nN=O(a^{-4}n)$.
\end{proof}

%% file: sections/appendix/A_linear.tex
\Appstart
\section{Proof of the linear depth equivalence}\label{app:linear}
Write $t=n+\ell$ for the length of a complete record. We first prove that even the weaker budget in condition 2 of \cref{thm:linear-depth} forces condition 3. The key is to impose two incompatible requirements on the \emph{same} score.

\begin{center}
\begin{tabularx}{\linewidth}{@{}p{.24\linewidth}X@{}}
\toprule
\textbf{Step} & \textbf{How the lower bound works}\\
\midrule
\key{Accumulate} & A single training sample must support decisions across a band of counts. Their losses add in one test (\cref{app:match}).\\
\key{Separate} & To pass every such test, there must be a bounded-energy score satisfying \eqref{dual} for every tilt.\\
\key{Preserve the signal} & At fixed resolution, the extra block has vanishing effect when $\ell=o(n)$. The bound \eqref{critical} then lets us refine the band while keeping $G_\infty(1)>0$.\\
\key{Bound the energy} & Orthogonality on the imaginary axis gives \eqref{gram}, forcing $G_\infty$ to vanish identically.\\
\bottomrule
\end{tabularx}
\end{center}
The finite cost lower bound and the constructive upper bound follow separately. The latter gives condition 1 from condition 3 (\cref{app:fit}).

\subsection{Why a single count can miss the obstruction}
It is useful to work first with counts. Write $b_{j,k}(q)=\binom jk q^k(1-q)^{j-k}$, $P_{G,j}(k)=\int b_{j,k}(q)\dd G$, and $a_{G,k}=g_k=\int(q-p)b_{n,k}(q)\dd G$. Conditional on the count, the order is uniform independently of $G$. We keep ordered observations in the formal theorem.

\paragraph{The limit of exact matching.}\label{app:match}
If two priors have the same count law at depth $n$, they integrate every polynomial of degree at most $n$ equally, since the $b_{n,k}$ form a basis. The integrand $(q-p)b_{n,k}(q)$ has leading coefficient $c_k=(-1)^{n-k}\binom nk$ in degree $n+1$. Subtract
$c_k\,2^{-2n-1}T_{n+1}(2q-1)$, where $T_j(\cos x)=\cos(jx)$. The recurrence $T_{j+1}(x)=2xT_j(x)-T_{j-1}(x)$ shows that this cancels the leading term. Only the subtracted term can contribute to the difference of gains, so
\[
 |g_k^+-g_k^-|\le 2^{-2n}\binom nk,\qquad
 \sum_k|g_k^+-g_k^-|\le 2^{-n}.
\]
When the optimal actions differ, either population's loss from using the other's rule at that count is bounded by the absolute difference. These bounds explain why we allow the training laws to differ.

\paragraph{Accumulating losses over counts.}
At $p=1/2$ let $\rho_j=b_{j,\cdot}(1/2)$. Compare two populations $G_+$ and $G_-$ with at least half their mass at $1/2$. Define
\[
 D^2=\sum_i\frac{(P_{+,t}(i)-P_{-,t}(i))^2}{\rho_t(i)}, \qquad
 A=\sum_k\pmax{\min(a_{+,k},-a_{-,k})}.
\]
If $4ND^2\le1$, every learner has worst regret at least $A/8$. Indeed the one-record affinity $\sum_i\sqrt{P_{+,t}(i)P_{-,t}(i)}$ is at least $1-D^2/2$, since the sum of the laws dominates $\rho_t$. The $N$-fold affinity is at least $7/8$. The sum of two error probabilities at any fixed target count is at least half the squared affinity by Cauchy--Schwarz, hence at least $\tfrac12(7/8)^2=49/128>1/4$. Multiply by the smaller opposing gain, sum and divide by two. The argument applies simultaneously to every policy.

\paragraph{A finite example for \cref{fig:witness}.} Take $n=64$, $\ell=4$ and
\[
 G_+=\tfrac12\delta_{1/2}+\tfrac{250}{506}\delta_{161/320}+\tfrac{3}{506}\delta_{9/20},
 \qquad G_-=\operatorname{Law}_{q\sim G_+}(1-q).
\]
The larger atom shifts the success rate up by $1/320$ and the rare atom shifts it down by $1/20$. Their effects partly cancel in the training law. Reflection still reverses the decision on every count from 23 through 41. Here $D^2\simeq0.00170020$, $A\simeq0.00102583$, so $N=147$ implies a regret of at least $0.00012822$ for one of the two laws.

For comparison, the best possible one-count certificate of this form obeys $4\sqrt t A_k/D\le 2\sqrt{t V_k}$, where $A_k$ is the corresponding summand and
\[
 V_k=2^{-t}\sum_{h=0}^\ell
 \frac{\binom nk^2\binom \ell h^2(2h-\ell)^2}{4\ell^2\binom t{k+h}} .
\]
In fact, conditioning $\one_{\{K=k\}}(Z/\ell-1/2)$ on the total $K+Z$ produces a score with second moment $V_k$ under $\rho_t$. Cauchy--Schwarz bounds its change in mean by $D\sqrt{V_k}$. In this example $4\sqrt{t}A/D=0.820615\ldots$, while $2\sqrt{t\max_k V_k}=0.533888\ldots$ for \emph{any} pair at these depths.

\subsection{The necessary score}
We prove the implication from item 2 to item 3. On a contrary subsequence we have $\ell/n\to0$ and $Nn\eps^2\le B^2$ for some fixed $B\ge1$. We will derive an entire function that is both nonzero and identically zero. The argument uses only finite mixtures of interior probabilities. This makes both the analytic construction and the testing step exact.

\subsubsection{A central band}
Encode successes and failures by signs $+1,-1$ and set $q=\ee^\theta/(2\cosh\theta)$. Then $a(\theta)=q-1/2=\tfrac12\tanh\theta$. For $j$ signs write $W_j$ for their sum and $\rho$ for the uniform law on the relevant ordered strings. The likelihood ratio with respect to $\rho$ is
\[
 L_j(\theta)=\exp(\theta W_j)\cosh(\theta)^{-j}.
\]
Fix an integer $d\ge1$, put $u=\sqrt n/d$, $M=2048d\eps$ and $\delta=\eps\sqrt n/B$. At $u\ge2$,
\begin{equation}\label{band}
 \Prb_0\{|W_n|\le u\}\ge\frac{1}{68d}.
\end{equation}
Indeed, subtract the sums of two independent blocks of $\floor{n/2}$ fair signs and use one remaining sign if needed. Each block has probability at least $1/2$ in $[-4\sqrt n,4\sqrt n]$ by its second moment. Divide the interval into at most $16d+1$ cells of width $u/2$. The chance that both sums land in the same cell is at least $1/(4(16d+1))$. The remaining sign costs at most one. The proof in \texttt{Collision.lean} obtains the block mass from the moment generating function.

\subsubsection{From arbitrary rules to a linear constraint}
For each real $\theta$ define a vector on ordered training records and a scalar
\[
 v_\theta(x)=\sqrt{\rho(x)}\big(L_t(\theta;x)-L_t(-\theta;x)\big),
 \qquad b_\theta=\frac{a(\theta)\ee^{-u\theta}}{\cosh(\theta)^n}.
\]
Take a finite mixture $H$ over $\theta$, with averages $v_H,b_H$. Compare $\tfrac12(\delta_0+H)$ and $\tfrac12(\delta_0+\check H)$ in half-log-odds coordinates, where $\check H$ is the reflection of $H$. For either sign of $\theta$, $w\mapsto a(\theta)\exp(\theta w)$ is nondecreasing. Throughout the band in \eqref{band}, the first gain at target history $y$ is at least $\rho(y)b_H/2$ and the other is at most its negative.

If $b_H>M$ and $\norm{v_H}_2<\delta$, the two training laws sum to at least $\rho$ and differ by $\sqrt\rho\,v_H/2$. Now $N\delta^2\le1$. The same affinity argument applies since the one-record squared Hellinger distance (sum of squared root differences) is at most $\delta^2/4$, so the product affinity is at least $7/8$. This gives maximum regret at least $M\Prb_0(|W_n|\le u)/16>\eps$. Thus the convex hull of $(v_\theta,b_\theta)$ misses the open cylinder $\{\norm v_2<\delta,\ b>M\}$.

Separate these sets. The coefficient of $b$ is positive because the cylinder is unbounded above and its projection contains the origin in the interior, while $(0,0)$ belongs to the hull. After normalization we obtain a real vector $w$ satisfying
\begin{equation}\label{dual}
 b_\theta\le 2M+\langle w,v_\theta\rangle,\qquad \norm w_2\le 2M/\delta .
\end{equation}
The constants allow slack. No structural assumption on the original rule enters this necessary condition.

\subsection{Why the score cannot exist at sublinear depth}
Put $A=u w$, so $\norm A_2\le4096B=:K_0$. For the finitely many indices with $u<2$ at fixed $d$, set $A=0$. Introduce
\[
 F_{d,n}(z)=\sum_x A(x)\sqrt{\rho(x)}
 \left[\exp\big(z W_t(x)/u\big)-\exp\big(-z W_t(x)/u\big)\right].
\]
It is odd, entire and real on the real axis. Cauchy--Schwarz and $\cosh s\le\exp(s^2/2)$ imply
\[
 |F_{d,n}(z)|\le 2K_0\exp\big(4d^2(\RePart z)^2\big)
\]
when $t\le2n$. Apply \eqref{dual} at $\theta=\pm x/u$, $x\ge0$. With
$A_n(x)=\frac u2\sinh(x/u)\cosh(x/u)^{\ell-1}$ this gives
\[
 A_n(x)\ee^{-x}-e_n(x)\ \le\ F_{d,n}(x)\
 \le A_n(x)\ee^x+e_n(x),\qquad
 e_n(x)=2uM\cosh(x/u)^t\le4096\eps\sqrt n\,\ee^{d^2x^2}.
\]
The order of the next two limits matters.

\subsubsection{First let the history length tend to infinity}
Hold $d$ fixed. Local boundedness gives a locally uniform subsequential limit $G_d$. Because $\ell/u^2=d^2\ell/n\to0$ and $\eps\sqrt n\to0$, on $x\ge0$ it obeys
\[
 \tfrac x2\ee^{-x}\le G_d(x)\le\tfrac x2\ee^x .
\]
The local bound inherited from $F_{d,n}$ grows with $d$. Setting $\RePart z=0$ gives $|F_{d,n}(\ii y)|\le2K_0$, independent of $d$, as is the real-axis bound. A critical Phragm\'en--Lindel\"of argument removes the dependence throughout the plane. In Lean, \texttt{Sector.lean} uses the exponential map to reduce a narrower sector to the horizontal-strip theorem~\citep{kudryashov2024strip}.

In the first quadrant consider $G_d(z)\exp(-3z+\ii\alpha z^2)$ with $\alpha>0$. At $z=x+\ii y$ its modulus is bounded by $2K_0\exp(4d^2x^2-3x-2\alpha xy)$. This is at most $2K_0$ when $y\ge 2d^2x/\alpha$. The remaining sector has opening $\beta<\pi/2$. Its lower and upper rays have bounds independent of $d,\alpha$. To see that these extend inside, choose $2<\nu<\pi/\beta$ and multiply by
$\exp(-\xi \ee^{-\ii\nu\beta/2} z^\nu)$, $\xi>0$. The added decay is uniform in angle and dominates quadratic growth on expanding arcs. Use the maximum modulus principle and let $\xi\downarrow0$. Now let $\alpha\downarrow0$ and use oddness and conjugation. We have proved
\begin{equation}\label{critical}
 |G_d(z)|\le C\exp(3|\RePart z|)\quad\text{for every }d .
\end{equation}

\subsubsection{Then let the inverse band width tend to infinity}
By \eqref{critical} there is a locally uniform limit along $d\to\infty$. Call it $G_\infty$. It obeys $G_\infty(1)\ge1/(2\ee)$. In the machine proof a weaker positive bound is enough. The extra information on the imaginary axis will force a contradiction.

\subsubsection{A continuum of separated frequencies}
For any fixed finite set $S\subset\RR$, independence of the signs gives
\[
 \sum_x\rho(x)\left|\sum_{y\in S}\ee^{\ii yW_t(x)/u}\right|^2
  =\sum_{a,b\in S}\cos((a-b)/u)^t .
\]
At fixed $d$ and all sufficiently large $n$, the off-diagonal terms are bounded by $\exp(-2(a-b)^2d^2/\pi^2)$. This follows from $|\cos x|\le\exp(-2x^2/\pi^2)$ for $|x|\le\pi/2$ and $t\ge n$. Thus for all sufficiently large $d$ and, given $d$, all sufficiently large $n$, the sum is at most $2|S|$. By Cauchy--Schwarz applied to the two signed exponential sums and passage to both limits,
\begin{equation}\label{gram}
 \left|\sum_{y\in S}G_\infty(\ii y)\right|^2\le 8K_0^2 |S|.
\end{equation}
If $G_\infty(\ii y_0)\ne0$, continuity supplies arbitrarily many distinct nearby points whose values are all within half the magnitude of $G_\infty(\ii y_0)$ of that value. The left side of \eqref{gram} would then grow quadratically in $|S|$. Thus $G_\infty$ vanishes on the imaginary axis and hence identically. This contradicts the lower bound at $1$. It proves the implication from item 2 to item 3, since any failure of the eventual linear lower bound supplies a subsequence with $\ell/n\to0$.

\subsection{A finite lower bound on cost}
To obtain the nonzero floor at $p=1/2$, take the two point populations parametrized by $\pm\theta$ with $\theta=64\eps\le1$. The signed advantages have magnitude $\tfrac12\tanh\theta\ge\theta/4$. All training observations \emph{and} the fresh target history form $Nt+n$ independent trials under each hypothesis. Their joint affinity is $\cosh(\theta)^{-(Nt+n)}$, at least $\exp(-1/8)\ge7/8$ when $(Nt+n)\eps^2\le1/16384$. The sum of error probabilities is at least $49/128$, so some regret exceeds $\eps$. This proves the last assertion in \cref{thm:linear-depth}.

The target history is free for purposes of the training cost. It still supplies statistical information in this test, which is why the additive term $n$ appears in the bound.

\subsection{Achievability with an observable rule}\label{app:fit}
For every public $p$, use $N=3m$ complete records in three independent batches. Write $K$ and $Z$ for the successes in the first $n$ and remaining $\ell$ observations on one object. Put $A=K/n-p$ and $Y=Z/\ell-p$. Choose $r>0$ with $mr^2\ge 1/(4n)+1/(4\ell)$. The half-width is $R=mr$. At equality $R=\tfrac12\sqrt{m(1/n+1/\ell)}$ grows as $\sqrt{m/n}$ when $\ell\asymp n$. Once $R\ge\max(p,1-p)$ it covers all counts.

\paragraph{Training.} In each batch maximize
$\sum_{i=1}^m Y_i\one_{\{|A_i|\le R\}}\one_{\{K_i\ge j\}}$
over integer thresholds $j=0,\ldots,n+1$. Break ties deterministically.

\paragraph{Deployment.} If $|A|>R$, choose another attempt when $A>0$. Otherwise take the majority of the three threshold decisions. This is itself a threshold rule.

\subsubsection{A simple variance identity}
Let $\mu(K)=\E[Y\mid K]$ and choose a nondecreasing version across counts. Indeed, for $k'>k$, $b_{n,k'}(q)b_{n,k}(q')\ge b_{n,k'}(q')b_{n,k}(q)$ if $q\ge q'$. Multiplying the difference by $q-q'$ and integrating proves the claim on occupied counts. The conditional mean is used only in the proof. Set the comparator to $B(K)=\one_{\{\mu(K)\ge0\}}$. Conditional independence and orthogonal projection give
\begin{equation}\label{variances}
 \E(Y-\mu)^2+\E(\mu-A)^2
 =\E(Y-A)^2=\E[q(1-q)](1/n+1/\ell)\le mr^2 .
\end{equation}
If the default outside the band errs, $|\mu|\le(\mu-A)^2/(mr)$. Its contribution to expected regret is at most $r$.

\subsubsection{A weak tail bound for a single fit}
On the band put $f=|\mu|$ and $z=(1-2B)(Y-\mu)$, and set both to zero elsewhere. For any threshold, let $D$ be the set of counts where it disagrees with $B$. Its empirical gain over $B$ is $\sum_i\one_{D}(K_i)(z_i-f_i)$. The two directions of disagreement give two nested families. By \eqref{variances},
\[
 \E z^2\le mr^2,\qquad
 \E[\one_D f^2]\le 2mr\,\E[\one_D f]+mr^2 .
\]
The latter uses $\mu^2\le 2mr|\mu|+(\mu-A)^2$ on the band.

Fix $b\ge r$. Within one nested family take its smallest set with population loss $a=\E[\one_D f]\ge b$, if any. Chebyshev bounds the chance that its empirical sum of losses is at most $ma/2$ by $8r/a+4r^2/a^2\le12r/b$. On the complementary event every set with loss at least $b$ has sample loss above $mb/2$. Given the $K_i$, the centered residuals are independent. Ordering by inclusion and applying the maximal inequality for partial sums gives, after averaging, an upper bound $4r^2/b^2$ on the chance of a noise sum reaching $mb/2$. The maximal inequality follows by partitioning according to the first crossing and using zero conditional means for all future increments.

The probability that any empirical winner in this family has loss at least $b$ is at most $16r/b$. Adding both directions and the default contribution gives, for a single batch's population regret $R$, $b\Prb(R\ge b)\le64r$ for every $b>0$.

\subsubsection{A finite expectation bound}
For every pair of fitted rules the majority regret is at most the sum of their two regrets. This holds pointwise at every count. Thus $R_{\rm maj}\ge b$ requires at least two independent regrets to be at least $b/2$. Consequently,
\[
 b^2\Prb(R_{\rm maj}\ge b)\le3(128r)^2\le(256r)^2.
\]
Sum the tail bound over dyadic intervals starting at $256r$. The expected regret is at most $768r$. Choosing
\[
 r=\eps/768,\qquad
 m=\left\lceil\frac{1/(4n)+1/(4\ell)}{r^2}\right\rceil
\]
proves the implication from item 3 to item 1 since $3m(n+\ell)=O_c(\eps^{-2})$ when $\ell\ge cn$ and $n\eps^2\to0$. Item 1 implies item 2 by specialization. We have not optimized the numerical constant $768$.

\subsection{A narrower observable band}\label{app:screen}
\begin{proof}[Proof of Proposition~\ref{prop:screen}]
Use the same $r$ as in the proposition. Imagine generating all fresh outcomes and concealing those outside the band. This leaves the fitted decision unchanged. Within the band the preceding inequalities still apply, since $w\le mr$ follows from $(\log m-1)_+\le m$ and $r^2\ge1/(4mn)$. In particular the two nested families and their common second-moment bound are unchanged after restriction.

Outside the band compare the default directly to the action knowing $q$. This bounds the oracle loss from above, since the band is determined by $K$. Given $q$, put $d=|q-p|$. Choosing the wrong action outside requires a one-sided deviation of at least $d+w$. By Hoeffding,
\[
 d\Prb_q(\text{wrong default outside})\le d\,e^{-2n(d+w)^2}
 \le\frac{e^{-2nw^2}}{2\sqrt{en}}
 \le\frac1{2\sqrt{nm}}\le r.
\]
The second inequality maximizes $d e^{-2nd^2}$ over $d\ge0$. Thus the bound on a single batch, and consequently the majority bound, still hold. The cost expression follows by summing the probability of requesting each extra block.
\end{proof}

\paragraph{When screening saves observations.}
If $G$ has a density bounded by $M_0$, each count has probability at most $M_0/(n+1)$ by the beta integral. There are at most $2nw+1$ counts in the band. The retested fraction therefore tends to zero in expectation when $\log m=o(n)$ with $n\to\infty$. For $G=\delta_p$, by contrast, the probability of falling outside the band is at most $2e^{-2nw^2}$ and vanishes as $m\to\infty$. The screen then retests nearly every task even though both actions are equally good.

\paragraph{When the empirical rule suffices.}
Relative to an oracle observing $q$, a mistake by $a_0$ (Proposition~\ref{prop:plugin}) costs $d=|q-p|$ and requires a one-sided deviation of at least $d$. For densities bounded by $M_0$, Hoeffding's inequality gives
\[
 \Reg_G(a_0)\le\int_0^1 |q-p|e^{-2n(q-p)^2}\,\mathrm dG(q)
 \le 2M_0\int_0^1 x e^{-2nx^2}\,\mathrm dx\le\frac{M_0}{2n}.
\]
For fixed $M_0$, $a_0$ achieves $O(1/n)$ regret without training. At cost $O(n^2)$, matching this rate uniformly over finitely supported priors requires linear retest depth (proof of \cref{thm:linear-depth}).

\paragraph{Estimating a shared fallback.}
Suppose $p$ is common to all tasks. Estimate it by the mean $\hat p$ of $s\ge1$ independent $\Bern(p)$ trials, separate from all training and target histories. At continuation probability $a\in[0,1]$, the conditional regret in \eqref{eq:regret} as a function of posterior gain $z$ is
\[
 z_+-az=\max\{(1-a)z,-az\}.
\]
Both slopes have magnitude at most one. Conditional on $\hat p$, fit the rule for that value. Replacing $\hat p$ by the true fallback $p$ shifts every posterior gain by $\hat p-p$ and raises regret by at most $|\hat p-p|$. Thus a uniform bound $e$ for known fallbacks becomes
\[
 e+\E|\hat p-p|\le e+\sqrt{p(1-p)/s}\le e+1/(2\sqrt{s}).
\]
Choosing $e=\eps/2$ and $s=\lceil\eps^{-2}\rceil$ preserves the optimal cost order at linear depth.

%% file: sections/appendix/B_early_stopping.tex
\Appstart
\section{Early stopping and actual expenditure}\label{app:early-stopping}
We first prove the fixed-cap consequence of \cref{thm:early-stopping} and then make the dependence on the cap explicit. Set $a_n=\eps\sqrt n$. Suppose along a subsequence $a_n\to0$, $C\le D/\eps^2$ and $\beta=\eps^2 B\to0$. The cap is $T=Mn$ for a fixed integer $M\ge2$. Every training query, including a query on a task that is subsequently discarded, counts toward $C$.
\subsection{A bound for a single stopped record}
Let $W_s$ be the sum of $s$ independent fair signs with filtration $\Filt_s$. For $t\ge2$, let $Z_t=f(W_t)$ have mean zero, $Z_s=\E_0[Z_t\mid\Filt_s]$ for $s\le t$, and set
\[
 h_t(w)=\exp(2|w|/\sqrt t),\qquad V_t=\E_0[h_t(W_t)Z_t^2].
\]
\begin{lemma}[Stopped score]\label{lem:stopped-score} Every stopping time $\tau\le t$, possibly zero, satisfies
\[
 \E_0 Z_\tau^2\le 12\,(\E_0\tau/t)\,V_t .\tag{S1}
\]\end{lemma}
\subsubsection{Conditional mass near the origin}
For $s\le t/2$ and $|x|\le 2\sqrt t$ on the walk's lattice, the density of $W_t$ given $W_s=x$ relative to the unconditional law at $w$ is at most $2h_t(w)$. To see this, take a path with $|x|$ identical signs followed by cancelling pairs. The likelihood ratio for each identical sign is at most $1+|w|/t$ when conditioning on $W_t=w$, by sampling without replacement. For the remaining pairs write $\rho_j(v)=\Prb_0(W_j=v)$. Removing any pair at remaining length $j$ multiplies the ratio by
\[
 \rho_{j-2}(v)/\rho_j(v)=(j^2-v^2)/(j(j-1))\le j/(j-1).
\]
The product is at most $t/(t-s)\le2$. Paths of zero conditional mass satisfy the bound immediately. Each path ending at $x$ gives the same density ratio.

\subsubsection{Before and after the first exit}
Let $\sigma$ be the earlier of $\lfloor t/2\rfloor$ and the first $s$ with $|W_s|\ge\sqrt t$. For $s<\sigma$, a martingale increment is the next sign times
\[
 \E_0[Z_t(W_t-W_s)/(t-s)\mid\Filt_s].
\]
This follows by exchangeability of the remaining signs conditional on their sum. By Cauchy--Schwarz and the density bound its square is at most $2V_t/(t-s)\le4V_t/t$. Summing stopped variances gives $\E_0 Z_{\tau\wedge\sigma}^2\le4V_t\E_0\tau/t$.

Set $A=\{\tau\ge\sigma\}\in\Filt_\sigma$. Since $\E_0 W_{\tau\wedge\sigma}^2=\E_0(\tau\wedge\sigma)$, the hit event costs at most $\E_0\tau/t$ in probability and reaching the time cutoff costs at most $3\E_0\tau/t$. At $\sigma$, $|W_\sigma|\le2\sqrt t$. Hence
\[
 \E_0[\ind_A Z_\tau^2]\le\E_0[\ind_A Z_t^2]\le 2 V_t\Prb_0(A)\le 8V_t\E_0\tau/t.
\]
Adding the two bounds proves (S1). The last argument applies to any nonnegative terminal function, including $Z_t^4$.

\subsection{From one row to an adaptive transcript}
The reduction to one stopped tape is related to the coin decomposition of \citet{lee2021uncertainty} (Lemma~18 in the \href{https://arxiv.org/abs/1904.09228v3}{extended version}). They vary a mixture weight. Here we must track which part of the information was purchased after the initial $n$ draws.

Fix any finitely supported probability $H$ on $\mathbb R$. Use half-log-odds $h/\sqrt n$, so a sign has success probability $q_h=(1+\tanh(h/\sqrt n))/2$. In the two worlds take
\[
 G_\pm=(1-\lambda)\delta_{1/2}+\lambda\,\operatorname{Law}_{h\sim H}(q_{\pm h}),
 L_s(h)=\frac{\exp(hW_s/\sqrt n)}{\cosh(h/\sqrt n)^s},
 Z_s=\int[L_s(h)-L_s(-h)]\,dH(h).
\]
Here $0<\lambda\le1/2$. Under fair signs $Z_s$ is a mean-zero martingale.

\subsubsection{Why interleaving rows is allowed}
For now truncate the total number of calls at a deterministic limit. Fix the random seed and all other rows' tapes under $G_+$. The number $\tau$ read from this row is a stopping time on its own tape. Write $\mathsf P_+,\mathsf P_-$ for the transcript laws including the seed. The transcript likelihood ratio is the product of the rowwise stopped likelihood ratios, since the choice of the next row uses the same policy in both worlds. Average its logarithm under $G_+$ row by row. Each conditional expectation is a stopped-row KL divergence with the \emph{same} outside tapes held fixed under both row laws.

The stopped densities relative to fair signs differ by $\lambda Z_\tau$ and are both at least $1/2$. Bounding KL by chi-squared gives
\[
 \KL(\mathsf P_+\|\mathsf P_-)\le 2\lambda^2\sum_i\overline\E_i Z_{\tau_i}^2 .
\]
Here $\overline\E_i$ uses a fair tape for $i$ and the plus environment elsewhere. Expectations of nonnegative functions are at most twice their all-plus values. In particular the sums of expected lengths and excesses are bounded by $2C,2B$.

\subsubsection{Discarding a negligible tail in information}
Write $\beta=\eps^2B\to0$, $k=\lfloor n\sqrt\beta\rfloor$, $t=n+k$ and $T=Mn$. Up to $t$ use (S1). On $\{\tau_i>t\}$, Jensen's inequality bounds the second moment by the terminal one on this event. Use the exit time
\[
 \sigma'=\min\{t,\lfloor T/2\rfloor,\inf\{s:|W_s|\ge\sqrt{T}\}\}.
\]
This extra cutoff at $t$ ensures $\tau_i>t$ implies $\tau_i\ge\sigma'$ even when $M>2$. The probability of reaching the exit is at most $(4+M)\overline\E_i\tau_i/T$, by the preceding stopped-walk estimate and $1/t\le M/T$. At exit $|W_{\sigma'}|\le2\sqrt{T}$. The conditional mass bound therefore gives
$\overline\E_i[\ind_{\{\tau_i\ge\sigma'\}}Z_T^4]=O_{H,M}(\overline\E_i\tau_i/T)$, since $\sup_n\E_0[h_T(W_T)Z_T^4]<\infty$ by the fair-walk exponential moment bound and finite support of $H$. Also $\sum_i\overline\Prb_i(\tau_i>t)\le 2B/(k+1)$, using the corresponding fair-row probabilities. Cauchy--Schwarz over events and rows gives
\[
 \sum_i\overline\E_i Z_{\tau_i}^2
 \le 24(C/t)V_t+O_{H,M}\!\left(\sqrt{\frac{B}{k+1}\frac{C}{T}}\right)
 \le a_n^{-2}\big[24D V_t+o_{H,M}(1)\big].\tag{S2}
\]
Indeed $B/(k+1)\le\sqrt\beta/a_n^2$, including $B=0$. This uniform bound passes to the full transcript by monotone convergence of KL on increasing transcript fields. Finite expected cost guarantees termination almost surely.

\subsection{A Gaussian inequality forced by learning}
Let $\gamma$ be the standard normal law and let $d\ge1$ be an integer. Define
\[
 \nu(dx)=e^{2|x|}\gamma(dx),
 b_d(h)=\tfrac h2 e^{-h^2/2-h/d},\qquad
 v_h(x)=e^{-h^2/2}(e^{hx}-e^{-hx}).
\]
Write $b=\int b_d(h)\,dH(h)$ and $v_H=\int v_h\,dH(h)$. We show for an absolute $K$ that
\[
             b\le K\sqrt D\,d\,\norm{v_H}_{L^2(\nu)}.\tag{S3}
\]
The assertion is automatic for $b\le0$. Fix $d,H$ with $b>0$. Only now take $n\to\infty$.

\subsubsection{A central test band forces distinguishability}
On $|W_n|\le\sqrt n/d$ in the test item, the signed action gain under $G_+$, expressed as a density relative to the fair history, is
\[
 \lambda\int(q_h-1/2)L_n(h)\,dH(h)\ \ge\ \lambda b/(2\sqrt n)
\]
for large $n$. Each integrand is increasing in $W_n$. Evaluating at $-\sqrt n/d$ and multiplying by $\sqrt n$ gives limit $b$ after integration. Reflection gives the opposite bound for $G_-$. The fair probability of the band is eventually at least $1/(3d)$ by the central limit theorem.

Let $R_+,R_-$ denote the two regrets. Take $\lambda=64d\,a_n/b$, eventually below $1/2$. At each history in the band, the two error probabilities sum to at least $1-\TV(\mathsf P_+,\mathsf P_-)$ since the training data were collected before the fresh item. Thus
\[
 \max(R_+,R_-)\ge \frac{\lambda b}{12d\sqrt n}
                 (1-\TV(\mathsf P_+,\mathsf P_-)).
\]
The claimed regret forces total variation above $1/2$, hence KL at least $1/2$. In (S2), $t/n\to1$ gives $V_t\to\norm{v_H}_{L^2(\nu)}^2$ by the central limit theorem and uniform exponential integrability. Inserting $\lambda$ proves (S3), for example with $K=4096$. The error in (S2) may depend on $H$ because $H$ was fixed before passing to the limit.

\subsubsection{One separating function for every finite mixture}
For any finite set of $h$'s, minimize $\max_h(b_d(h)-\langle g,v_h\rangle_\nu)$ on the real Hilbert ball of radius $K\sqrt D\,d$. Restrict to their span. Finite-dimensional minimax against weights on those $h$'s gives value at most zero by (S3). Weak compactness and the finite intersection property give a single $g_d$ in that ball with $\langle g_d,v_h\rangle_\nu\ge b_d(h)$ for every real $h$.

\subsection{The separating function cannot exist}
Extend the pairing linearly in its second argument to complex functions. Form the odd entire function
\[
 F_d(z)=d^{-1}\int g_d(x)\big(e^{dzx}-e^{-dzx}\big)\,\nu(dx).
\]
Gaussian tails justify differentiation on compact sets. Testing both $h=du$ and $h=-du$ in the separation inequality yields the exact, two-sided real bounds
\[
 \tfrac u2 e^{-u}\le F_d(u)\le\tfrac u2 e^u\quad(u\ge0).
\]
In particular $F_d'(0)=1/2$. Cauchy--Schwarz and the Gaussian moment bound give $|F_d(z)|\le A\exp(Bd^2(\RePart z)^2)$ with $A,B$ independent of $d$. Increase $A$ so $|F_d(x)|\le A e^{2|x|}$ on the real axis.

\subsubsection{Remove the dependence on the resolution}
In the upper right quadrant multiply by $\exp(-2z+i\alpha z^2)$, with $\alpha>0$. For $x=\RePart z\ge0$, $y=\operatorname{Im}z\ge Bd^2 x/(2\alpha)$ the product has modulus at most $A$. The positive real ray has the same bound. Between these rays the opening $\omega$ is strictly below $\pi/2$, while growth is at most order two. To apply the maximum principle there, choose $2<s<\pi/\omega$ and damp further by
\[
 \exp(-\delta e^{-is\omega/2}z^s).
\]
Its exponent has real part at most $-\delta |z|^s\cos(s\omega/2)$ throughout the sector. Let the outer radius tend to infinity, then $\delta\downarrow0$, then $\alpha\downarrow0$. Oddness and conjugation now give $|F_d(z)|\le A e^{2|\RePart z|}$ everywhere.

\subsubsection{A fixed derivative needs nonvanishing energy}
Cauchy's estimate on the unit disk gives $|F_d(iy)|\ge y/4$ for $0< y\le\min(1/2,1/(8Ae^2))$, uniformly in $d$. Indeed the Taylor remainder is at most $2Ae^2y^2$. Yet the density $w=d\nu/dx$ is bounded. Put $f=g_dw$, so $\norm{f}_2^2\le\norm{w}_\infty K^2 Dd^2$. By Plancherel for $\widehat f(t)=\int e^{itx} f(x)\,dx$,
\[
 \int_{\mathbb R}|F_d(iy)|^2dy
 \le \frac{8\pi}{d^3}\norm{f}_2^2=O_D(d^{-1}).
\]
Letting $d\to\infty$ contradicts the uniform lower bound and settles the case of bounded $T/n$. We fixed the finite alternatives before taking the Gaussian limit. For growing $T/n$, we now track how this ratio affects the tail term in (S2).

\subsection{A bound uniform in the depth cap}
Fix $D>0$. If \cref{thm:early-stopping} fails, take counterexamples indexed by integers $j\to\infty$ with $\delta=1/j$ and $\kappa=4j$. Write $T\ge n$ for the original integer cap and $T'=\max\{T,2n\}$, $m=T'/n$. Then $n\ge j$, $a_n=\eps\sqrt n\le1/j$, and
\[
  \beta=\eps^2 B<\exp(-4jT/n)\le \exp(-2jm).
\]
Repeat (S2) using $T'$ in place of the fixed cap. For each fixed finite $H$ put $a=\max_{h\in\operatorname{supp}H}|h|$. Since $|Z_{T'}|\le2\exp(a|W_{T'}|/\sqrt n)$, the moment generating function of a fair sign gives
\[
 \E_0[h_{T'}(W_{T'})Z_{T'}^4]\le 32\exp((2+4a\sqrt m)^2/2).
\]
The exit probability coefficient is $(4+m)/T'\le3/n$. Thus, after multiplying (S2) by $a_n^2$, its tail term is at most
\[
 O_H(1)\,e^{O_H(m)} a_n^2
 \sqrt{\frac{B}{k+1}\frac Cn}
 \ \le\ O_{D,H}(1)\,\exp(O_H(m)-jm/2)=o(1).
\]
Here $k=\lfloor n\sqrt\beta\rfloor$ and $t/n\to1$. The leading term in (S2) is unchanged. This gives (S3) for every fixed finite $H$ with the same universal constant as before, contradicting the energy bound. This proves \cref{thm:early-stopping}. For $\eps=1/n$ and $B\le n^2/\log n$, taking logarithms gives $\kappa T/n\ge\log\log n$.

\paragraph{Consequence for allocation.}
Fix a cap $T\le Mn$ with constant $M\ge2$ and take $b=\exp(-\kappa M)$.

Choose a population with expected excess at least $b/(2\eps^2)$. Records of length at most $(1+c)n$ contribute excess at most $cC$. With $c=b/(4D)$ the remaining records supply at least $b/(4\eps^2)$ in expectation. Each contributes at most $(M-1)n$, so at least $b/[4(M-1)n\eps^2]$ such records are required in expectation on that population.

\subsection{A lower bound on the number of independent tasks}\label{app:breadth}

Suppose the learner observes the exact success probabilities of all $N$
training tasks and the ordered history of a fresh target. The population law
is unknown and $p=1/2$. For $n,N\ge1$, even in this experiment
\[
 R^{\rm exact}_{n,N}\ge
 \max\left\{\frac{1}{128N\sqrt n},\frac{7}{1024n\sqrt N}\right\}.
\]
These rates let us simulate any finite retesting design on the same tasks.

\begin{proof}
Use the support $q_\pm=1/2\pm h$ and two laws placing masses
$w_\pm=w_0\pm\delta$ on $q_+$. The training distributions $P_\pm$ are products
of $N$ Bernoulli laws on the two labels. Let $L_k,R_k$ denote the target
count probabilities at $q_+,q_-$. The weighted advantages are
$g_\pm(k)=h(w_\pm L_k-(1-w_\pm)R_k)$. Conditional on the count, order is
uniform under both laws. The sum of the two action error probabilities at
each opposed count is at least $1-\operatorname{TV}(P_+,P_-)$. Averaging
the risks gives
\[
 R^{\rm exact}_{n,N}\ge
 \tfrac12(1-\operatorname{TV}(P_+,P_-))
 \sum_k[\min\{g_+(k),-g_-(k)\}]_+ .
\]
By Cauchy--Schwarz, $\operatorname{TV}^2\le1-\rho^2$ for affinity
$\rho=\sum_x\sqrt{P(x)Q(x)}$. Affinity multiplies, so for $m$ draws
from a symmetric pair $1/2\pm u$ the variation is at most $2u\sqrt m$.

First take $w_0=1/2,\ \delta=1/(4\sqrt N),\ h=\delta/(2\sqrt n)$.
Training variation is at most $1/2$ and target count variation is at most
$\delta$. Dropping the positive part bounds the sum below by
$h(2\delta-\operatorname{TV}(L,R))\ge h\delta$, giving the first term.

Next take $k=\lfloor n/2\rfloor$, $h=1/(4\sqrt n)$ and $\delta=1/(8\sqrt N)$.
Choose $w_0=R_k/(L_k+R_k)$, equal to $1/2$ for even $n$ and $1/2+h$ for
odd $n$. From $\sqrt{x^2-\delta^2}\ge x-\delta^2/x$ for $x\ge\delta$,
the one-sample affinity is at least $1-\delta^2/(w_0(1-w_0))$.
Hence training variation squared is at most $2N\delta^2/(w_0(1-w_0))\le1/6$.
At this count $g_+=-g_-=h\delta(L_k+R_k)$ and
\[
 L_k+R_k
 =2^{1-n}\binom nk(1-1/(4n))^k\ge\frac{7}{8\sqrt n}.
\]
Indeed $c_n=2^{-n}\binom n{\lfloor n/2\rfloor}$ satisfies
$c_{2j+2}=c_{2j+1}$ and $c_{2j+3}/c_{2j+1}=(2j+3)/(2j+4)$.
Starting at $c_1=1/2$, induction gives $c_n\ge1/(2\sqrt n)$ because
$(2j+3)^3-(2j+1)(2j+4)^2=6j+11$. The last factor is at least
$1-k/(4n)\ge7/8$. Keeping this single count and using
$1-\operatorname{TV}\ge1/2$ proves the second term. \end{proof}

%% file: sections/appendix/C_extensions.tex
\Appstart
\section{Two unknown arms and exact count matching}\label{app:extensions}
\subsection{Two different decisions at the same score difference}

Consider equal weights on hard tasks $(q_0, q_1) = (0.2, 0.4)$ and easy tasks $(0.8, 0.6)$ with $n = 2$ trials per arm.
Both $(K_0, K_1) = (0,0)$ and $(2,2)$ have zero difference $K_1 - K_0 = 0$, yet the posterior favors arm~1 on $(0,0)$ (likelihoods $0.2304 : 0.0064$) and arm~0 on $(2,2)$ (likelihoods $0.0064 : 0.2304$).
Any difference-only rule incurs regret at least $\frac{1}{2}(0.2304 - 0.0064) \times 0.2 = 0.0224$ ($2.24$~pp) even with infinite training data.

\subsection{A lower bound for two unknown arms}
\subsubsection{A separate binary choice at each difficulty level}
For \cref{thm:two-arm}, take $J=1+\lfloor\sqrt n/12\rfloor$ equiprobable groups, with $u_j=1/3+4(j-1)/\sqrt n$, $j=1,\ldots,J$. Put
\[
 q_0=u_j,\qquad q_1=u_j+\sigma_j\Delta,\qquad
 \Delta=\frac{1}{32\sqrt{n+C/J}} ,
\]
where $\sigma$ ranges over all sign vectors. Average uniformly over these vectors. A comparator knowing the vector can infer the group by rounding the arm-0 frequency to the nearest grid point, with error at most $2e^{-8}$ by Hoeffding. Its loss relative to a fully informed action is therefore at most $2e^{-8}\Delta$.

\paragraph{Information per group.}
We use the adaptive change of measure in \citet[Lemma~1 and Appendix~A]{kaufmann2016complexity}. Enlarge the transcript by the group labels without changing the policy or its cost. Compare $\sigma$ and the vector with bit $j$ flipped, conditional on the fresh group being $j$. Only arm 1 of group $j$ changes. All means lie in $[1/4,3/4]$. If $N_j$ is the number of such training queries, the KL chain rule bounds the divergence by $22\Delta^2(\E_\sigma N_j+n)$ since a single draw costs at most $4\Delta^2/(3/16)$. For unbounded stopping times apply this calculation to the first $b$ queries and the target, forcing a default action if training has not ended. Its extra error is at most $C/b$. Let $b\to\infty$. Average over uniform $\sigma,j$. Training precedes the fresh group, hence $\sum_j\E_\sigma N_j\le C$. By Pinsker and Jensen, average TV is at most $\sqrt{11}/32$. Pairing the two orientations, the average sign error is at least $(1-\sqrt{11}/32)/2$. Subtract the comparator's error to obtain at least $\Delta/3$ regret.

Thus $\Reg_2^\star(n,C)\ge 1/(96\sqrt{n+C/J})$, and $C\ge J((96\eps)^{-2}-n)\gtrsim\sqrt n/\eps^2$ if $\eps\sqrt n\to0$. The factor $\sqrt n$ counts distinguishable difficulty levels, each carrying an independent sign.

\ifarxiv\clearpage\fi
\subsubsection{When a one-dimensional rule does suffice}
If $q_0+q_1=1$, flipping arm 0 converts the sample to $2n$ Bernoulli observations of mean $q_1$. Regret is twice that for fallback $1/2$. More generally, assume the full Bayes action belongs to a known nested family on the history. Let $A$ and $Y$ be the empirical arm differences in the history and fresh paired retests. Then $\E(Y-A)^2\le1/(2n)+1/(2\ell)$ for $\ell$ retests per arm. With posterior gain $\mu=\E[Y\mid \text{history}]$, the argument in \cref{app:fit} applies on the band, with the empirical difference as default outside it, giving $O((nN)^{-1/2})$ for $\ell\asymp n$. Here $N$ counts training items. As an example, if the two logits have a constant sum, write them as $c-u,c+u$. The $u$-dependent likelihood is proportional to $\exp(u(K_1-K_0))$ times a factor depending only on $u,c,n$. Monotone likelihoods and the increasing arm advantage give the required threshold.

\input{sections/appendix/C_pair}
\ificml\clearpage\fi
\subsection{The loss from matching only the target count}
\subsubsection{Information at one count}
For \cref{thm:cell-wise}, it suffices to consider a point mass at $q\in[1/4,3/4]$. Write $b=\Prb_q(X=k)$ and $v=q(1-q)$. Information in the missing indicator and the reported count adds up to
\[
 I_k(q)=\frac{(b')^2}{b(1-b)}+\frac{bn}{v}
       =\frac{(k-nq)^2b}{(1-b)v^2}+\frac{bn}{v}.
\]
For $b_{j,i}=\Prb_q(\Bin(j,q)=i)$, summing the absolute values of
$(i-(j+1)q)b_{j+1,i}=(j+1)v(b_{j,i-1}-b_{j,i})$ gives $\max_i b_{j,i}\le1/(2\sqrt{(j+1)v})$ by unimodality and Cauchy--Schwarz. In particular $b\le1/2$. Split $n=r+s$ as evenly as possible. Square the sum of the two centered counts, bound by twice the sum of squares, and condition each term on its own count. This gives
\[
 (k-nq)^2 b\le 2rv\max_i b_{s,i}+2sv\max_i b_{r,i}
 \le\sqrt{2nv}\le\sqrt{n/2}.
\]
Since $v\ge3/16$, it follows that $I_k(q)\le48\sqrt n$.

\subsubsection{Compare two nearby populations}
The target count has information $n/v\le6n$. The conditional row scores have mean zero for each $k$, so the joint information is at most $I=6n+48N\sqrt n$. Set $q_\pm=1/2\pm\delta$ with $\delta=1/(2\sqrt I)$. Integrating the Euclidean speed of the square-root probability vector, at most $\sqrt I/2$, bounds total variation by $\delta\sqrt I=1/2$. The average testing error is at least $1/4$. A wrong action costs $\delta$ under either point prior, proving the claim.

For $N\ge1$, restricting the reports increases minimax regret by a factor of order $\min(\sqrt N,n^{1/4})$ relative to full records. \Cref{app:lean} proves the reverse bound with a two-group vote.

%% file: sections/appendix/C_pair.tex
\ificml\clearpage\fi
\subsection{Learning with two unknown success rates}\label{app:pair}
An arm's success count locates the task on a difficulty scale. A difference of counts discards this information. We use both counts and pool training records across nearby pairs.

\begin{figure}[!ht]
\centering
\includegraphics[width=\linewidth]{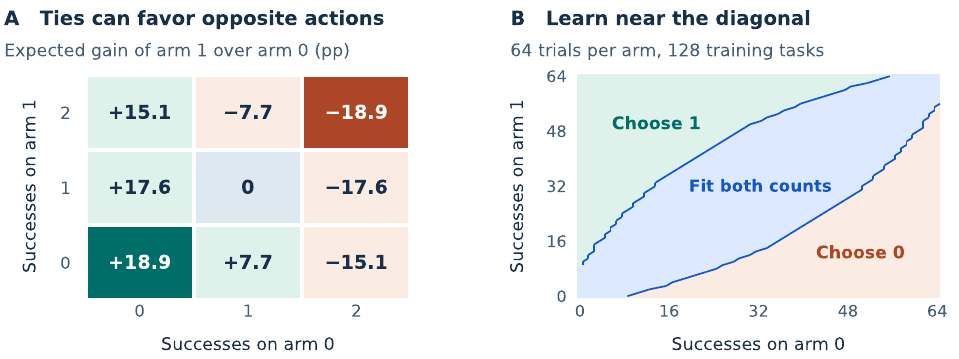}
\caption{\textbf{Why the two counts matter.} In A, both arms have two trials. In the equal mixture of hard and easy tasks at the start of this appendix, two failures on each arm favor arm 1. Two successes on each favor arm 0. In B, blue marks the cells where the rule learns the decision. Outside this region it takes the arm with more successes.}
\label{fig:twoarm}
\end{figure}

\paragraph{A fixed design.}
Assume independent tasks from an arbitrary joint law of $(q_0,q_1)$ and independent draws conditional on that pair. On each of $N$ training tasks take $2n$ observations per arm. On a fresh target the learner and oracle see $n$ observations per arm. With $C=4nN$ the rule has expected regret
\begin{equation}
 \label{eq:pair-bound}
 O\!\left(\min\{n^{-1/2},n^{-1/4}N^{-1/2}\}\right)
 =O\!\left((n+C/\sqrt n)^{-1/2}\right).
\end{equation}
Both arms count toward the budget. The learner uses no extra trials on the target.

\paragraph{The rule.}
For $N<\sqrt n$, choose the arm with the larger count, breaking ties in favor of arm 1. If this choice is wrong even relative to the true rates, $|q_1-q_0|$ is at most the absolute error in their estimated difference. Its expectation is at most $1/\sqrt{2n}$. For $N\ge\sqrt n$ define
\[
 w_i=\sqrt{1+\min(i,n-i)},\quad r_{ij}=\frac{|i-j|}{w_i+w_j},
 \quad L=(N/\sqrt n)^{1/4}.
\]
For target counts $(i,j)$ use the same empirical decision if $r_{ij}>L$. Otherwise learn whether to keep or reverse it. Let $\sigma=1$ if $j\ge i$ and $-1$ otherwise, and put $a=|i-j|/n$.

\paragraph{One training task informs many target counts.}
Let $X_b,Z_b$ be the two counts for arm $b$, each from $n$ trials. Given the totals $S_b=X_b+Z_b$, the first counts have independent hypergeometric laws. Set
\[
 h_i(s)=\frac{\binom ni\binom n{s-i}}{\binom{2n}s},
 \qquad h=h_i(S_0)h_j(S_1),\qquad
 y=\sigma\frac{(S_1-j)-(S_0-i)}{n},\qquad U=hy ,
\]
with out-of-range coefficients zero. Keep the empirical choice if the mean of $U$ across tasks is nonnegative. This averages over every split of the two records, using the totals alone. Write $X=(X_0,X_1)$ and $Y=\sigma(Z_1-Z_0)/n$. Then $U=\E[\ind\{X=(i,j)\}Y\mid S_0,S_1]$. Its mean $\mu$ is the gain from the empirical choice weighted by the cell probability. An error in its sign costs $|\mu|$.

\ificml\clearpage\fi
\subsubsection{Bounding the combined error over all count pairs}
The constants below are uniform over all joint laws, including those with mass at zero or one.

\paragraph{Size of the region.}
The ratio of consecutive nonzero values of $h_i(s)$ is
$(n-s+i)(s+1)/[(s+1-i)(2n-s)]$. It exceeds one exactly when $s<2i$ for $0<i<n$. The endpoint counts have their maxima at $0$ and $2n$. Central binomial bounds give
\[
 \max_s h_i(s)=\binom{2i}i\binom{2n-2i}{n-i}\Big/\binom{2n}n\lesssim 1/w_i.
\]
Hence $h\le H_{ij}=c/(w_iw_j)$ for an absolute $c$. For $R\ge1$,
\begin{equation}\label{eq:pair-strip}
 \sum_{r_{ij}\le R} H_{ij}\lesssim R\sqrt n,\qquad
 \sum_{i,j}\frac{H_{ij}}{1+r_{ij}^2}\lesssim\sqrt n .
\end{equation}
By symmetry take $w_i\ge w_j$. For each $i$, $|i-j|\le 2Rw_i$. If $w_i>4R$, then $w_j^2\ge w_i^2-|i-j|\ge w_i^2/2$, so the sum of $1/w_j$ here is $O(R)$. Otherwise there are $O(R^2)$ indices, whose reciprocal widths also sum to $O(R)$ by ordering them from the endpoints. Sum against $1/w_i$, then use dyadic intervals in $r_{ij}$ for the second bound.

\paragraph{Noise at the endpoints.}
Write $D=(Z_1-X_1)-(Z_0-X_0)$ and $T=|D|/(w_{X_0}+w_{X_1})$. Uniformly in the pair of rates,
\[
 \E D^4\lesssim n^2,\qquad \E T^4\lesssim 1 .
\]
For one arm put $\lambda=n\min(q,1-q)$ and $U_0=Z-X$. Expanding a sum of $n$ independent centered differences gives $\E U_0^{2s}\lesssim_s\lambda+\lambda^s$ for $s=2,4$. Each nonzero term uses at most $s$ distinct indices, each contributing at most $2\lambda/n$ in absolute expectation. Both $X$ and $n-X$ have mean at least $\lambda$, so $\Prb(w_X^2<1+\lambda/2)\le2e^{-\lambda/8}$. On this event Cauchy--Schwarz bounds the fourth moment contribution by $\sqrt{2e^{-\lambda/8}\E U_0^8}=O(1)$. Else divide the fourth moment by $(1+\lambda/2)^2$. This gives $\E(U_0/w_X)^4\lesssim1$, and summing over arms proves both bounds.

\paragraph{Inside the region.}
Let $t_{ij}=\E[h(y-a)^2\ind\{|y-a|\ge a\}]$. Since $y^2-2ay=(y-a)^2-a^2$,
\[
 \E U^2\le H_{ij}\E[hy^2]\le H_{ij}(2a\mu+t_{ij}).
\]
By Chebyshev, the cell loss for $\mu\ne0$ is at most
$\min\{|\mu|,2aH_{ij}/N+H_{ij}t_{ij}/(N|\mu|)\}\le 2aH_{ij}/N+\sqrt{H_{ij}t_{ij}/N}$. Zero means cost nothing. On the region $a\lesssim L/\sqrt n$, so the first terms sum to $O(L^2/N)$. Conditioning back on the split, $|Y-a|=|D|/n$ in the cell. On $|Y-a|\ge a$ we have $r_{ij}\le T$. Therefore
\[
 \sum_{i,j}(1+r_{ij}^2)t_{ij}\le n^{-2}\E[D^2(1+T^2)]\lesssim 1/n .
\]
By Cauchy--Schwarz and \eqref{eq:pair-strip} the square-root terms sum to $O(n^{-1/4}/\sqrt N)$.

\paragraph{Outside the region.}
The cost of keeping the empirical choice is $(-\mu)_+\le\E[\ind\{X=(i,j)\}(-Y)_+]$. For $Y<0$ we have $-Y\le|D|/n$ and $T\ge r_{ij}>L$. Summing gives at most $\E[|D|T^2]/(nL^2)\lesssim 1/(\sqrt n L^2)$. The two contributions balance at our choice of $L$.
\[
 \Reg \ \lesssim\ \frac{L^2}{N}
   +\frac{1}{n^{1/4}\sqrt N}
   +\frac{1}{\sqrt n L^2}
 \ =\ \frac{3}{n^{1/4}\sqrt N}.
\]
For $N\ge\sqrt n$, this gives \eqref{eq:pair-bound}.

\paragraph{Arbitrary budgets.}
If $C<8n\sqrt n$, the empirical choice costs no training trials and has regret at most $1/\sqrt{2n}\le 3/\sqrt{2(n+C/\sqrt n)}$. Otherwise take $N=\lfloor C/(4n)\rfloor\ge C/(8n)\ge\sqrt n$. Substitution into \eqref{eq:pair-bound} proves the upper bound in \cref{thm:two-arm}. Since $J\asymp\sqrt n$, the adaptive lower bound matches it.

%% file: sections/appendix/D_lean_map.tex
\clearpage
\section{Formal verification and the cost of exact matching}
\label{app:lean}
We formalized all sixteen numbered theorems, propositions and lemmas in Lean~4 with Mathlib~\citep{mathlib2020library,moura2021lean}. The declaration \texttt{Threshold.RC2.allResults} in \texttt{AllResults.lean} proves their conjunction. The \href{https://github.com/glin93/how-deep-should-we-retest/blob/v1.0.0/supplement/evidence/PROOFS.md}{proof guide} pairs each statement with its Lean type and records where the formal proof takes a different route. The numerical experiments and floating-point computations have separate reproducibility checks.

\begin{center}
\small
\begin{tabularx}{\linewidth}{@{}p{.24\linewidth}X@{}}
\toprule
\textbf{Statement file} & \textbf{Scope}\\
\midrule
\texttt{ReleaseMain} & Results 3.1--3.5, including the finite cost floor and separate worst expected costs for all trials and retests.\\
\texttt{ReleaseRisk} & Theorems 3.6 and 3.7, Proposition 4.1 with the stated logarithmic band, the equal-budget separation in Figure~1 and Theorem H.1 with arbitrary ties.\\
\texttt{ReleaseAppendix} & Lemma C.1 with constant 12, Theorem G.1 and Lemmas G.2--G.6 including the two-axis bound and simultaneous construction of scores.\\
\bottomrule
\end{tabularx}
\end{center}

\paragraph{Observation and cost.}
The prior is a Borel probability on $[0,1]$, or on $[0,1]^2$ for two unknown arms. Each task draws a fresh parameter or pair. The joint law may correlate the two rates. A sequential policy can revisit a row, change arms or stop after any observation. Its running time may be unbounded. Conditional on a finite path, the factor from the observations is common to all private random seeds producing the path. Averaging the remaining factors preserves the cost and risk for every prior. The upper bounds implement the complete designs one observation at a time. For \cref{thm:early-stopping}, Lean uses a finite-horizon bound followed by a limit in the horizon, while \cref{app:early-stopping} uses a Gaussian limit.

\paragraph{Proofs and checks.}
For \cref{thm:depth-penalty}, reflection gives a lower bound at $p=1/2$. To obtain the local bound in Lemma~\ref{rate:axis}, both proofs bound a primitive of $F^2$ on a truncated quadrant. The upper bound uses one family of scores across all resolutions. For \cref{thm:two-arm}, a finite-path comparison replaces the KL argument. The 490 modules for the numbered results and the separate \texttt{Design.lean} proofs of the density and shared-fallback bounds in \cref{app:screen} use Lean and Mathlib 4.12.0 with \texttt{--trust=0} and warnings as errors. Kernel replay uses only \texttt{propext}, \texttt{Classical.choice} and \texttt{Quot.sound}.

\paragraph{The reverse comparison after \cref{thm:cell-wise}.}
Write $a=\min(\sqrt N,n^{1/4})$, $n\ge5$, $N\ge1$. The restricted experiment has minimax regret between $a/(64\sqrt{nN})$ and $64a/\sqrt{nN}$. With complete records the bounds are $1/(256\sqrt{nN})$ and $39/\sqrt{nN}$ by testing two point masses and the protected fit. For the restricted upper bound, use the empirical rule if $N\le\sqrt n$. Otherwise split the rows into two groups of $m=\lfloor N/2\rfloor$, discarding a possible extra row. For target count $k$, put $d=|k/n-1/2|$ and $s=1$ if $k/n\ge1/2$, $s=-1$ otherwise. Each report contributes $U=s(Y/n-1/2)$, with $U=0$ for a missing report. Reverse the action indicated by $s$ only if both group sums are negative.

Let $\mu=\E U$, $t_k=\E[(U-d)^2\ind\{|U-d|>d\}]$ and $v$ be the probability of one negative sum. On $|U-d|\le d$ we have $U^2\le2dU$, so $\E U^2\le2d\mu+t_k$. A negative sum requires at least one negative report, whence $v\le m\Pr(U<0)$ and $d^2v\le mt_k$. The factor $\mu$ already includes the probability of target count $k$. For $\mu>0$, Chebyshev gives $\mu v\le2d/m+\sqrt{t_k/m}$, so the regret contribution is $\mu v^2\le3\sqrt{t_k/m}$. For $\mu<0$ it is $|\mu|(1-v^2)\le2\sqrt{t_k/m}$. With $w_k=1+nd^2$ and $D=(Y-X)/n$, a row contributes to only one cell and a positive contribution requires $|D|>d$. Hence $\sum_k w_k t_k\le\E[D^2+nD^4]\le4/n$. Indeed, conditional on the rate, $nD$ is a sum of $n$ independent centered differences bounded by one in absolute value, with second and fourth moments at most $n$ and $n+3n(n-1)$ respectively.

To sum over cells write $z=k-n/2$, $R=\sqrt n$ and $f(z)=z/(R+|z|)$. For $z$ and $z+1$ of the same sign, clearing the denominators gives $1/w_k\le4R(f(z+1)-f(z))$. When $-1\le z\le 0$ the increment is at least $1/(R+1)$. Telescoping now yields $\sum_k 1/w_k\le8\sqrt n$. Cauchy--Schwarz and $N\le3m$ give
\[
 3\sum_k\sqrt{t_k/m}\le3\sqrt{\frac{4}{nm}\,8\sqrt n}\le\frac{64}{n^{1/4}\sqrt N}.
\]
Thus the ratio of restricted to full minimax regret lies between $a/2496$ and $16384a$ (\texttt{MatchRate.lean}).

%% file: sections/appendix/E_experiments.tex
\Appstart
\section{Replay design and numerical results}
\label{app:experiments}
\subsection{Repeated binary outcomes on MATH500}
MATH500 draws on the MATH benchmark~\citep{hendrycks2021math,lightman2024verify}. For each of the 500 problems, we sample without replacement from the 100 correctness labels in the \href{https://huggingface.co/datasets/hazyresearch/MATH500_with_Llama_3.1_8B_Instruct_v1/tree/a1cde34d0d6da0ea00920e115256a48990963287/data}{Hazy Research archive} (revision \texttt{a1cde34d}). The data card reports that grading combined programmatic checks with GPT-4o-mini judgments.

We use five random folds of 100 (seed 20261216). For each held-out fold, we draw 2,000 training sets from the other 400 problems, without replacement within each set. Under i.i.d. Bernoulli sampling, drawing distinct positions independently of outcomes preserves independence given $q$. Given $s_i$ successes on problem $i$, the count in $n$ draws follows $\Hypergeom(100,s_i,n)$.

\paragraph{A common rule for the pooled archive.}\label{app:pooled}
For a rule that continues with probability $a(k)$, the mean gain over the fallback on the 500 archived problems is $\sum_k a(k)\widehat g_k$, where
\[
 \widehat g_k=\frac{1}{500}\sum_{i=1}^{500}
 \frac{\binom{s_i}{k}\binom{100-s_i}{n-k}}{\binom{100}{n}}
 \left(\frac{s_i-k}{100-n}-p\right).
\]
Here $(s_i-k)/(100-n)$ is the remaining success rate. At $n=8$, $p=1/2$, exact summation gives $\widehat g_k<0$ for $k\le4$ and $\widehat g_k>0$ otherwise. The best common count rule on this archive is therefore $K\ge5$ ($63.11186\%$). This is an ex post reference for the pooled labels, and the sign at four successes varies across folds. Held-out means of $62.90159\%$ and $63.05698\%$ for $80\times9$ and $45\times16$ imply a $73.9\%$ reduction in the gap.

\paragraph{Reallocation and correction.}
In \cref{fig:allocation} $n=8$, $p=1/2$. Let $S$ be the total successes in a training record of length $t>n$ and $K\sim\Hypergeom(t,S,n)$. Average over possible splits to score a threshold $j$.
\[
 U_j(S)=\E\!\left[\left(\frac{S-K}{t-n}-p\right)\ind\{K\ge j\}\mid S\right].
\]
We maximize the mean of these scores for the 9- and 16-trial designs. For $N$ existing histories, let $I$ be a uniform subset receiving a second block, $S_i$ the resulting total and $h_j(k)=(k/n-p)\ind\{k\ge j\}$. The corrected score is
\[
 \frac1N\sum_i h_j(K_i)+\frac1{|I|}\sum_{i\in I}
 \big[U_j(S_i)-\E[h_j(K_i)\mid S_i]\big].
\]
For fixed $j$, the score is unbiased for the mean gain on the selected training problems when we average over both the initial histories and the random allocation and outcomes of the second blocks. Conditioning on the observed histories can introduce bias. We break ties by proximity to $np$, then by the smaller threshold, and evaluate on separate problems.

\paragraph{Paired resampling.}
For \cref{tab:math500-alloc}, we average each held-out task's value over 2,000 fits, then resample paired differences within folds at fixed fits and labels (20,000 replicates, seed 20261216, percentile intervals)~\citep{efron1979bootstrap}. Training pools overlap, so fold differences describe split sensitivity~\citep{bengio2004cv}.

At 720 trials we also drew 100 problems with replacement per fold, keeping fold membership and labels fixed. For each of 1,000 resampled datasets we rotated the held-out fold, redrawing histories and refitting both designs 2,000 times per fold. The central 95\% of differences for $45\times16$ spanned $[0.141,0.173]$ points against $80\times9$ and $[-0.108,0.013]$ against $K\ge5$.

\begin{table}[!ht]
\centering
\caption{Paired differences in success (pp) with conditional 95\% intervals. The first four rows use $80\times9$ or $320\times9$ as the baseline.}
\label{tab:math500-alloc}
\small
\begin{tabular*}{\linewidth}{@{}l@{\extracolsep{\fill}}rr@{}}
\toprule
Comparison & 720 trials & 2,880 trials\\
\midrule
New pool, 16 trials & $+0.155\ [0.141,0.170]$ & $+0.028\ [0.013,0.044]$\\
Fixed, deep only & $-0.571\ [-0.600,-0.542]$ & $-0.004\ [-0.010,0.002]$\\
Fixed, corrected & $-0.070\ [-0.079,-0.062]$ & $+0.003\ [-0.003,0.010]$\\
Empirical rule & $+0.210\ [0.135,0.285]$ & $+0.059\ [-0.013,0.130]$\\
\midrule
New pool vs. empirical & $-0.055\ [-0.119,0.010]$ & $-0.031\ [-0.088,0.027]$\\
\bottomrule
\end{tabular*}
\end{table}

\ificml\clearpage\fi
\subsection{Holding the records fixed}
\Cref{tab:math500-gl} uses the same 16-trial records for every estimator. The raw estimator uses the two blocks of eight in the known-standard construction~\citep[Sec.~3]{gupta1984empirical}. Its cell score averages the second-block advantage times the indicator of a matching initial count. A threshold estimator maximizes the sum of cell scores above its cutoff. Rao--Blackwell conditioning~\citep{blackwell1947conditional} averages each score over splits given the total. Once the total is available, the data restriction of \cref{thm:cell-wise} no longer applies.

\begin{table}[!ht]
\centering
\caption{Extra successes per 100 decisions over always using the fallback. Both conditioned methods are reported to three decimals.}
\label{tab:math500-gl}
\small
\begin{tabular*}{\linewidth}{@{}l@{\extracolsep{\fill}}rr@{}}
\toprule
Training rule & 45 tasks & 180 tasks\\
\midrule
Raw cell scores, continue on ties & 12.557 & 13.028\\
Raw cell scores, empirical rule on ties & 12.743 & 13.039\\
Threshold from the original split & 12.880 & 13.052\\
Conditioned cell scores, continue on ties & 13.057 & 13.081\\
Threshold from conditioned scores & 13.057 & 13.081\\
\bottomrule
\end{tabular*}
\end{table}

\subsection{Screening before collecting another block}\label{app:replay-screen}
We use $n=\ell\in\{8,16,32\}$, $p\in\{1/4,1/2,3/4\}$ and three batches of $m\in\{15,60\}$ tasks sampled from the pool without replacement. The same initial counts and potential extra outcomes are used for each paired comparison. We mask unrequested outcomes before computing gains and verify that replacing them by arbitrary sentinel values leaves all fitted thresholds unchanged. In this experiment ties favor the threshold closest to $\lfloor np\rfloor+1$, then the smaller one. The full comparator uses every second block, with no screening. The empirical comparator uses only the new task's first $n$ observations. For $n=16$, 45 tasks and $p=1/2$, the paired 95\% ranges in points are $[0.012,0.015]$ against the full design and $[-0.063,-0.029]$ against the empirical rule. \Cref{tab:screen} reports all 18 settings.

\paragraph{A pooled tie check.}
Both positive estimates against $K/n>p$ occur at $n=8$ and $p=1/4$. To understand why the comparator matters, consider the tie $K=2$. It occurs in $10.63\%$ of histories and the next draw then succeeds $27.37\%$ of the time. Without using difficulty labels, switching from $K\ge3$ to $K\ge2$ gains $0.251$ points on this archive. In a post hoc comparison using the same fits and folds, the paired differences for screening relative to $K\ge2$ are $-0.220$ $[-0.312,-0.130]$ and $-0.125$ $[-0.183,-0.068]$ points for $N=45$ and $180$, respectively.

\begin{table}[!ht]
\centering
\caption{Screening across three fallback rates on pooled MATH500. Costs include the initial records. The two differences subtract full retesting and the untrained rule $K/n>p$ from screening, respectively, in percentage points. An asterisk marks a positive gain below $0.0005$ points. The final column gives pointwise 95\% paired intervals for the latter difference, varying held-out problems at fixed fits.}
\label{tab:screen}
\small
\begin{tabular*}{\linewidth}{@{}l@{\extracolsep{\fill}}rrrrrrr@{}}
\toprule
$p$ & $n$ & Tasks & All trials & Mean paid & vs. full & vs. empirical & 95\% interval\\
\midrule
0.25 & 8 & 45 & 720 & 477 & $+0.016$ & $+0.031$ & $[-0.024,0.087]$\\
 & 8 & 180 & 2,880 & 2,229 & $0.000$ & $+0.127$ & $[0.039,0.215]$\\
 & 16 & 45 & 1,440 & 928 & $+0.011$ & $-0.028$ & $[-0.050,-0.006]$\\
 & 16 & 180 & 5,760 & 4,058 & $0.000$ & $-0.003$ & $[-0.042,0.037]$\\
 & 32 & 45 & 2,880 & 1,743 & $+0.008$ & $-0.019$ & $[-0.029,-0.011]$\\
 & 32 & 180 & 11,520 & 7,331 & $+0.000^{*}$ & $-0.024$ & $[-0.042,-0.005]$\\
\midrule
0.5 & 8 & 45 & 720 & 457 & $+0.027$ & $-0.087$ & $[-0.127,-0.048]$\\
 & 8 & 180 & 2,880 & 2,123 & $0.000$ & $-0.053$ & $[-0.109,0.003]$\\
 & 16 & 45 & 1,440 & 883 & $+0.014$ & $-0.046$ & $[-0.063,-0.029]$\\
 & 16 & 180 & 5,760 & 3,819 & $0.000$ & $-0.049$ & $[-0.077,-0.020]$\\
 & 32 & 45 & 2,880 & 1,659 & $+0.010$ & $-0.015$ & $[-0.021,-0.009]$\\
 & 32 & 180 & 11,520 & 6,921 & $+0.000^{*}$ & $-0.025$ & $[-0.040,-0.011]$\\
\midrule
0.75 & 8 & 45 & 720 & 472 & $+0.020$ & $-0.120$ & $[-0.160,-0.080]$\\
 & 8 & 180 & 2,880 & 2,216 & $0.000$ & $-0.084$ & $[-0.130,-0.040]$\\
 & 16 & 45 & 1,440 & 916 & $+0.011$ & $-0.055$ & $[-0.071,-0.039]$\\
 & 16 & 180 & 5,760 & 4,024 & $+0.000^{*}$ & $-0.055$ & $[-0.079,-0.030]$\\
 & 32 & 45 & 2,880 & 1,709 & $+0.007$ & $-0.020$ & $[-0.025,-0.015]$\\
 & 32 & 180 & 11,520 & 7,193 & $+0.000^{*}$ & $-0.033$ & $[-0.044,-0.023]$\\
\bottomrule
\end{tabular*}
\end{table}
\ificml\clearpage\fi
\subsection{Problem difficulty}
To check whether the comparison depends on problem mix, we fit a separate rule for each difficulty group defined by the archive. We combine levels 1 and 2 so that all groups have enough training tasks. With $n=8$, $p=1/2$ and $C=720$, we use eight folds within each group and 2,000 repetitions per fold (seed 4242026). This stratified replay has a different training pool from the pooled analysis.

\begin{table}[!ht]
\centering
\caption{Extra successes per 100 decisions over always using the fallback. Longer records outperform the uniform extra trial in all groups. Changing only the decision at four successes changes the ranking on the easiest group.}
\label{tab:math500-levels}
\small
\begin{tabular*}{\linewidth}{@{}l@{\extracolsep{\fill}}rrrrr@{}}
\toprule
Level & Tasks & $K\ge 5$ & $K\ge 4$ & $80\times 9$ & $45\times 16$\\
\midrule
1--2 & 133 & 24.803 & 25.176 & 24.895 & 25.015\\
3 & 105 & 14.983 & 14.917 & 14.761 & 14.917\\
4 & 128 & 8.957 & 8.736 & 8.642 & 8.806\\
5 & 134 & 4.011 & 3.667 & 3.690 & 3.837\\
\bottomrule
\end{tabular*}
\end{table}

\paragraph{What follows a tie?}
Draw a problem uniformly within a group and sample eight of its 100 outcomes without replacement. For problem $i$ with $s_i$ successes, let $w_i=\binom{s_i}{4}\binom{100-s_i}{4}/\binom{100}{8}$. Given a tie of positive probability, the next draw succeeds with probability $\sum_i w_i(s_i-4)/(92\sum_i w_i)$. The weights reflect how often each problem produces a tie.

\begin{table}[!ht]
\centering
\caption{Success on the next draw given four successes in eight attempts. The 95\% intervals resample problems within each row 20,000 times with the archived labels fixed (seed 4179). The last column averages over \emph{all} histories in the row, multiplying the tie frequency by the conditional gain over $p=1/2$.}
\label{tab:ties}
\small
\begin{tabular*}{\linewidth}{@{}l@{\extracolsep{\fill}}rrrr@{}}
\toprule
Level & Problems & Ties (\%) & Next success (\%) & Gain from continuing on ties (pp)\\
\midrule
1--2 & 133 & 7.08 & $55.26\ [51.31,59.45]$ & $+0.372$\\
3 & 105 & 9.55 & $49.31\ [45.63,52.87]$ & $-0.066$\\
4 & 128 & 9.00 & $47.54\ [44.01,50.97]$ & $-0.221$\\
5 & 134 & 9.31 & $46.31\ [43.24,49.22]$ & $-0.344$\\
\midrule
Pooled & 500 & 8.69 & $49.27\ [47.54,50.97]$ & $-0.063$\\
\bottomrule
\end{tabular*}
\end{table}

\paragraph{A fitted prior at the same cost.}
A beta-binomial rule can use all 720 trials on 90 histories of length eight. Following the moment approach of \citet[p.~86, Eqs.~(4.2)--(4.5)]{casella1985intro}, we estimate $\mu=\E q$ and $s=\E q^2$ by the sample means of $K/8$ and $K(K-1)/56$. Set $v$ to $\hat s-\hat\mu^2$ clipped to $[0,\hat\mu(1-\hat\mu)]$. The fitted prior concentration is $\hat\mu(1-\hat\mu)/\max(v,10^{-12})-1$, clipped to $[10^{-8},10^8]$. With concentration $b$, continue if $(K+b\hat\mu)/(8+b)>p$. The numerical tolerance for the numerator comparison is $10^{-10}$.

\begin{table}[!ht]
\centering
\caption{Deep design ($45\times16$) minus four alternatives under a 720-trial budget, in pp. Brackets give paired 95\% intervals varying the held-out problems at fixed fits. The pooled row uses all 500 problems in a fresh eight-fold split.}
\label{tab:pairedlevels}
\small
\setlength{\tabcolsep}{2pt}
\begin{tabular*}{\linewidth}{@{}l@{\extracolsep{\fill}}rrrr@{}}
\toprule
Level & vs. $80\times9$ & vs. $K\ge5$ & vs. $K\ge4$ & vs. beta-binomial\\
\midrule
1--2 & $+0.120\ [0.098,0.142]$ & $+0.211\ [-0.057,0.478]$ & $-0.161\ [-0.199,-0.125]$ & $-0.161\ [-0.198,-0.125]$\\
3 & $+0.156\ [0.125,0.187]$ & $-0.066\ [-0.210,0.077]$ & $0.000\ [-0.189,0.190]$ & $0.000\ [-0.189,0.189]$\\
4 & $+0.164\ [0.133,0.195]$ & $-0.150\ [-0.228,-0.072]$ & $+0.071\ [-0.147,0.286]$ & $-0.150\ [-0.228,-0.072]$\\
5 & $+0.147\ [0.116,0.178]$ & $-0.174\ [-0.213,-0.137]$ & $+0.169\ [-0.088,0.421]$ & $-0.174\ [-0.213,-0.137]$\\
\midrule
Pooled & $+0.152\ [0.139,0.166]$ & $-0.052\ [-0.118,0.014]$ & $+0.011\ [-0.073,0.097]$ & $-0.019\ [-0.029,-0.009]$\\
\bottomrule
\end{tabular*}
\end{table}
With 16 trials per task the estimated success rate exceeds that with nine trials in all four groups. On the pooled split the deep design falls between the two empirical rules. A beta-binomial fit using only eight trials per problem leads the deep design by 0.019 points.

\subsection{Two probes on SkillsBench}
Posterior rankings compare models~\citep{hariri2026pass}. A gain in average performance can hide tasks that a model solves only without a skill~\citep{tank2026regression}. We therefore pair conditions by task and configuration. \citet[Table~I]{zhang2026skilllift} analyze 8,769 paired runs after filtering two exports. Our source is the aggregate registry~\citep{skillsregistry2026}.

The registry at revision \texttt{37484902} reports counts of perfect scores in $87\times18\times2=3{,}132$ cells, each summarizing three runs. Since run order is unobserved, we average over all permutations of the three labels independently in each condition and hold out the final position in each arm for scoring. Both policies spend two observations. The first switches after two misses with the skill, while the second switches only when the first no-skill attempt is perfect and the first with-skill attempt fails. Their estimated switching rates are 42.83\% and 6.79\%, respectively.

\begin{table}[!ht]
\centering
\caption{Change in held-out perfect-score rate (pp). The reference always using the skill scores 47.70\%. Intervals are percentile intervals across 50,000 bootstrap resamples of the 87 tasks, retaining all configurations and conditions within a task (seed 1741).}
\label{tab:skills}
\small
\begin{tabular*}{\linewidth}{@{}l@{\extracolsep{\fill}}rr@{}}
\toprule
Comparison & Change & 95\% interval\\
\midrule
Two misses vs. always use & $-0.93$ & $[-1.77,-0.06]$\\
One per arm vs. always use & $+0.24$ & $[-0.10,+0.62]$\\
One per arm vs. two misses & $+1.17$ & $[+0.42,+1.92]$\\
One per arm vs. matched rate & $+0.39$ & $[+0.07,+0.72]$\\
\bottomrule
\end{tabular*}
\end{table}

\paragraph{Matching the switching rate.}
Write $s_A,s_B$ for the two-miss and one-per-arm switching rates. For $0\le s_B\le s_A$ and $s_A>0$, retain each A switch independently with probability $s_B/s_A$ and use the skill otherwise. The expected switch rate is then $s_B$. If $d_A,d_B$ are gains over always using the skill, the final row reports $d_B-(s_B/s_A)d_A$. We recompute the ratio within each bootstrap resample. This descriptive comparison holds aggregate frequency fixed while allowing the rules to switch on different tasks.

\subsection{The cost of a longer record in the controlled experiment}\label{app:synthetic}
For each population in \cref{fig:witness}, we draw multinomial histograms with probabilities $P_{G,t}(s)$ for $t=64+\ell$, $\ell\in\{0,1,4,32,64\}$. At each cap $C=2^{11},2^{13},\ldots,2^{23}$ we use $\lfloor C/t\rfloor$ complete records, reusing the previous histogram and drawing independent increments (seed 6441).

We average the two populations equally. For $\ell>0$ we use $U_j$ with history length 64. Split ($\ell=0$) uses length 32 and a uniform 32-subset of the target trials. After rounding mean scores to 11 decimal places, we break ties as in the replay. For each fitted cutoff $j$, the exact regret is $\sum_k(g_k)_+ - \sum_s P_{G,t}(s)U_j(s)$, with the first sum at length 64. At $2^{23}$ the standard errors of the two-population means are $0.000101$ and $0.000009$ percentage points for $\ell=1,64$.

\begin{table}[!ht]
\centering
\caption{Mean regret in percentage points. Each number includes the loss from using a shorter target history, if applicable. Lower values are better.}
\label{tab:synthetic}
\small
\begin{tabular*}{\linewidth}{@{}r@{\extracolsep{\fill}}rrrrr@{}}
\toprule
Budget cap & Split & $+1$ & $+4$ & $+32$ & $+64$\\
\midrule
2,048 & 0.054543 & 0.051772 & 0.052370 & 0.053228 & 0.054107\\
8,192 & 0.049372 & 0.049917 & 0.049191 & 0.048804 & 0.048956\\
32,768 & 0.041940 & 0.045916 & 0.043059 & 0.040797 & 0.040519\\
131,072 & 0.025745 & 0.039354 & 0.032365 & 0.026274 & 0.025025\\
524,288 & 0.008882 & 0.027762 & 0.018505 & 0.009953 & 0.008179\\
2,097,152 & 0.002148 & 0.014389 & 0.006958 & 0.002353 & 0.001664\\
8,388,608 & 0.000837 & 0.006030 & 0.002235 & 0.000695 & 0.000480\\
\bottomrule
\end{tabular*}
\end{table}

\paragraph{Checking the safeguard.}
For $\ell=64$, only $C=2^{11}$ ($N=16$) leaves counts outside the band in \cref{thm:split-risk}, namely $0$--$9$ and $55$--$64$. All $8{,}192$ fitted cutoffs lie in $[10,55]$, so the fitted and empirical actions agree there. The entire $+64$ curve is unchanged.

\paragraph{The cost of precision.}
At $2^{23}$ trials, the $+1$ design fits on 129,055 tasks, nearly twice the 65,536 used by $+64$. Yet the first budget in \cref{tab:synthetic} to bring mean regret below $0.01$ percentage points is $2^{23}$ for $+1$, $2^{21}$ for $+4$, and just $2^{19}$ for Split, $+32$ and $+64$.

%% file: sections/appendix/G_rates.tex
\Appstart
\section{The cost of intermediate depths at exponential precision}\label{rate:app:rates}
\begingroup
\def\Cad{C^\star_{\rm adapt}}
\def\Cfix{C^\star_{\rm full}}
\def\ph{\phi}
\def\logp{\log_+}
\def\CC{\mathbb C}
\def\ZZ{\mathbb Z}
\def\sinc{\operatorname{sinc}}
\def\ceil#1{\lceil #1\rceil}
\renewcommand{\Re}{\operatorname{Re}}
\renewcommand{\Im}{\operatorname{Im}}

\begin{theorem}[Intermediate depths]\label{thm:depth-penalty}
Fix $p=1/2$. Suppose $n\to\infty$, $1\le\ell\le n$, and $c_-n\le\log(1/(\eps\sqrt n))\le c_+n$ for fixed $0<c_-\le c_+<\infty$. Write $\Cfix(p)$ for the minimum training cost using a fixed number of complete records of length $n+\ell$. Let $\Cad(p)$ be the infimum of worst-case expected costs over adaptive procedures with the same cap, allowing interleaving and early stopping. Both costs require $\sup_G\Reg_G\le\eps$. Then
\begin{equation}\label{rate:eq:quant}
 \eps^2\Cad(p)\asymp\eps^2\Cfix(p)\asymp
 \max\left\{\frac{\sqrt n}{\ell^{3/2}},\
       \min\left\{\sqrt{\log n},(n/\ell)^{1/4}\right\}\right\}.
\end{equation}
The comparison constants may depend on $c_-,c_+$.
\end{theorem}

\paragraph{Two ways a decision can be hard.}
A single ambiguous count gives the first term. Many adjacent counts can instead change sign together. Resolving that interval gives the second term. The lower bound makes both tests difficult even when we charge only for trials actually observed. For the upper bound we use the same complete records across blocks of counts, reserving the most precise tests for the last few decisions within each block. Since $\Cad(p)\le\Cfix(p)$, these two bounds suffice.

\paragraph{Notation.}
Put $t=n+\ell$, $b_{j,k}(q)=\binom jk q^k(1-q)^{j-k}$, $P_{G,j}(k)=\int b_{j,k}\dd G$ and $a_{G,k}=\int(q-p)b_{n,k}(q)\dd G$. If $U_k$ is the conditional probability of continuing, averaged over target orderings given $k$ and the training transcript, then \eqref{eq:regret} becomes
\begin{equation}\label{rate:reg}
 \Reg_G=\E_G\sum_{k=0}^n \{\pmax{a_{G,k}}-a_{G,k}U_k\}.
\end{equation}
Throughout this appendix $c,C$ denote positive constants that may change from line to line. Define
\[
 \begin{gathered}
 v=np,\qquad b=\ell p,\qquad L=\log\frac{p}{\eps\sqrt v},\qquad R=\log(\ee+\min\{v,L\}),\\
 d_0=\max\{1,b,v/L\},\qquad D_1=\max\{v/R,\sqrt{vb}\}.
 \end{gathered}
\]
Here $L\asymp v\asymp n$, $d_0\asymp\ell$ and $R\asymp\log n$. Thus the right side of \eqref{rate:eq:quant} has order $\max\{\sqrt v/d_0^{3/2},\sqrt{v/D_1}\}$. Write $\logp x=\max\{0,\log x\}$ with $\logp0=0$.
\subsection{Cost of a stopped record}\label{rate:sec:stop}
Write $\rho_j(i)=b_{j,i}(p)$. For the reference population $\delta_p$ let $S_j$ be the number of successes after $j$ trials and $W_j=S_j-jp$. Set $v_t=tp\ge1$,
\[
 \Phi(x)=x\log(1+x/v_t)\quad(x\ge0),\qquad
 h(i)=v_t^{-1/2}\exp\{-a\Phi(|i-tp|)\},
\]
where $a>0$ is a sufficiently small absolute constant. Use a subscript $0$ for expectation or probability at the reference population.

\begin{lemma}[Stopping inequality]\label{rate:stop}
For every $f$ on $\{0,\ldots,t\}$ with $\E_0 f(S_t)=0$, put $M_j=\E_0[f(S_t)\mid X_1,\ldots,X_j]$ and $A_f=\sum_i h(i) f(i)^2$. For any stopping time $0\le \tau\le t$,
\begin{equation}\label{rate:st}
 \E_0 M_\tau^2\ \le\ C A_f\,\E_0\tau/t .
\end{equation}
\end{lemma}

The weight is intentional. With $f(S_t)=\one_{\{S_t=t\}}-p^t$, stop at the first failure or at $t$. Then $M_\tau=f(S_t)$ and $\E_0\tau=(1-p^t)/(1-p)$. Replacing $A_f$ by $\sum\rho_t f^2$ in \eqref{rate:st} would require a constant at least $t(1-p)/(1-p^t)$. This $f$ is proportional to a likelihood contrast between $\tfrac12(\delta_p+\delta_1)$ and $\delta_p$.

\begin{proof}
First note $\Phi(2x)\le4\Phi(x)$. For $\lambda\ge0$, $\log\E_0\exp(\pm\lambda W_j)\le jp(\ee^\lambda-1-\lambda)$. Apply the exponential maximal inequality up to $t$ with $\lambda=\log(1+x/v_t)$. It gives
\begin{equation}\label{rate:max}
 \Prb_0\!\left(\max_{j\le t}|W_j|\ge x\right)
 \le 2\exp\{-\Phi(x)/2\}.
\end{equation}
Indeed $(1+y)\log(1+y)-y\ge(y/2)\log(1+y)$ for $y\ge0$, by differentiation.

Write $R_\tau=\max_{j\le\tau}|W_j|$. For $x\ge4\sqrt{v_t}$ stop at the first time $|W_j|\ge x/2$ or at $\tau$, whichever is earlier. The martingale $W_j^2-jp(1-p)$ shows that the chance of reaching $x/2$ by $\tau$ is at most $4p\E_0\tau/x^2$. Overshoot is at most one, so to reach $x$ the remaining walk must move at least $x/4$. Conditional on reaching $x/2$ by $\tau$, the subsequent fresh increments satisfy \eqref{rate:max}. Hence
\[
 \Prb_0(R_\tau\ge x)\le C\frac{\E_0\tau}{t}\exp\{-\Phi(x)/32\}.
\]
Because $\Phi(4\sqrt{v_t})\le16$, integration yields, for $0<c<1/32$,
\begin{align}
 \E_0[\tau\exp(c\Phi(R_\tau))]&\le C_c\E_0\tau,\label{rate:stoptail}\\
 \E_0[\one_{\{\tau>\floor{t/2}\}}\exp(c\Phi(R_\tau))]&\le C_c \E_0\tau/t .\nonumber
\end{align}
For the first line use $\tau\le t$ on the tail. The second follows from $\one_{\{\tau>\floor{t/2}\}}\le2\tau/t$.

For $m\ge t/2$ we have a local bound
\begin{equation}\label{rate:binpeak}
 \rho_m(i)\le C v_t^{-1/2}\exp\{-c_1\Phi(|i-mp|)\}.
\end{equation}
Split $m$ into two comparable parts. For their counts to sum to $i$, one must deviate by at least $|i-mp|/2$. Apply \eqref{rate:max} to that part and the binomial peak bound $C/\sqrt{v_t}$ to the other. The latter follows, for instance, by Fourier inversion and $|1-p+p\ee^{\ii y}|^2=1-4p(1-p)\sin^2(y/2)$. Bounded $t$ is covered by increasing $C$.

At time $j$ with $m=t-j\ge t/2$ and $S_j=s$, use $\Phi(x+y)\le4(\Phi(x)+\Phi(y))$ and $4a<c_1$ to get
\[
 \frac{\rho_m(i)}{h(s+i)}\le C\exp\{4a\Phi(|W_j|)\},
 \qquad
 \E_0[f(S_t)^2\mid X_1,\ldots,X_j]\le C A_f\exp\{4a\Phi(|W_j|)\}.
\]
The conditional expectations of $f$ given, respectively, a success and a failure at the next step differ by
\[
 \sum_{i=0}^m f(s+i)\rho_m(i)\frac{i-mp}{mp(1-p)} .
\]
To see the identity, condition the $m$ remaining bits on their total $i$, so the first is successful with probability $i/m$. By Cauchy--Schwarz, the conditional variance of $M_{j+1}-M_j$ is bounded by the conditional second moment of $f(S_t)$ divided by $m$. Summing orthogonal increments through $\tau\wedge\floor{t/2}$ and invoking \eqref{rate:stoptail} gives $C A_f\E_0\tau/t$. On $\{\tau>\floor{t/2}\}$ conditional Jensen at $\tau$ bounds the second moment by that of $f(S_t)$ on the same event. Condition again at $\floor{t/2}$ and use \eqref{rate:stoptail}. This proves \eqref{rate:st} for $4a<\min(c_1,1/32)$.
\end{proof}

\subsubsection{Interleaving many records}
For probability vectors on full counts define the norm of their difference by
\begin{equation}\label{rate:distance}
 \norm{\Delta}_{\mathcal H}^2=\sum_i h(i)\left(\frac{\Delta_i}{\rho_t(i)}\right)^2.
\end{equation}
\begin{lemma}[Information under interleaving]\label{rate:inter}
Let $G_+,G_-$ each assign probability at least $1/2$ to $p$, let $\Delta=P_{+,t}-P_{-,t}$ and let $G_*=(G_++G_-)/2$. A rule with worst expected total cost $T_0$ produces transcript laws satisfying
\begin{equation}\label{rate:transcript}
 \TV(\Prb_+^{\rm tr},\Prb_-^{\rm tr})\le C\norm{\Delta}_{\mathcal H}\sqrt{T_0/t}.
\end{equation}
Here $G_*$ is sampled independently for each task.
\end{lemma}

\begin{proof}
Use $f(i)=\Delta_i/\rho_t(i)$ in Lemma~\ref{rate:stop}. The difference of prefix likelihood ratios with respect to $\delta_p$ is $M_j$. For a single record at any stopping time, the stopped likelihood ratios are exactly their prefix values, since a stopping condition given the prefix is common to both laws. For either sign,
\[
 \KL(P_*^\tau\Vert P_\pm^\tau)
 \le\chi^2(P_*^\tau\Vert P_\pm^\tau)
 \le\tfrac12\E_0 M_\tau^2
 \le C\norm{\Delta}_{\mathcal H}^2\E_*\tau/t .
\]
The middle inequality uses $P_\pm^\tau\ge P_0^\tau/2$ and the midpoint difference $M_\tau/2$. In the last step $\E_0\tau\le2\E_*\tau$.

Truncate the entire experiment after $J$ draws and include the random seed in the transcript. Index at most $J$ records by first contact. Pre-generate their full potential rows independently. For each fixed seed, following one observed path imposes precisely the requested prefixes on those rows. Thus the likelihood ratio of a path is the product of the per-row prefix likelihood ratios. Taking its logarithm and expectation under $G_*$ gives a sum. In summand $i$ fix the seed and all potential rows other than $i$ under this expectation. The number of draws $\tau_i$ from row $i$ is now a stopping time on that row alone, possibly zero. Indeed agreement through draw $j$ of this row determines whether the algorithm ever asks for draw $j+1$, regardless of interleaving. The conditional expectation of the summand is exactly its local stopped divergence. The conditioning holds the other rows fixed only to evaluate the expectation, with no likelihood contribution from their unseen suffixes.

Summing gives $\KL(\Prb_*^{\rm tr,J}\Vert\Prb_\pm^{\rm tr,J})\le C\norm{\Delta}_{\mathcal H}^2 T_0/t$. Apply Pinsker's inequality and the triangle inequality through the midpoint. The probability of an unfinished run at $J$ is at most $T_0/J$ under either law, which permits passage to the untruncated transcript.
\end{proof}

\subsection{Two populations and one score}\label{rate:sec:dual}
For a real logit shift $\theta$ define the centered Bernoulli generating function and tilted parameter by
\[
 \ph(z)=(1-p)\ee^{-2pz}+p\ee^{2(1-p)z},\quad
 q(\theta)=p\ee^{2(1-p)\theta}/\ph(\theta),\quad a(\theta)=q(\theta)-p.
\]
Write $L_{j,k}(\theta)=\exp(2(k-jp)\theta)/\ph(\theta)^j$. It equals $b_{j,k}(q(\theta))/\rho_j(k)$. We will often integrate over $q$, with endpoint values of these ratios given by continuity. Crucially
\begin{equation}\label{rate:monotone}
 m_k=\frac{a_{G,k}}{\rho_n(k)}=\int a(\theta)L_{n,k}(\theta)\dd G
 \quad\text{is nondecreasing in }k.
\end{equation}
For each $\theta$, $a(\theta)$ has the sign of $\theta$. Multiplication by $\ee^{2\theta}$ therefore increases the integrand. This normalization facilitates simultaneous inequalities over a band.

Take an interval $I=[k_-,k_+]\cap\ZZ$ near $v$, with $\rho_n(I)\ge c w/\sqrt v$, $1\le w\le\sqrt v$ and $|k_\pm-v|\le 2w$. We use either the nearest singleton to $v$ or the integers in $[v-w,v+w]$. The mass bound follows by Stirling's inequality for $|k-v|\le2\sqrt v$. Put $M=C_0\eps\sqrt v/w$ with a fixed sufficiently large $C_0$.

\begin{lemma}[Separation]\label{rate:duallem}
For $\delta>0$ at least one of the following holds.
\begin{enumerate}
 \item[(a)] $\Cad(p)\ge c\,t/\delta^2$.
 \item[(b)] There exist $\lambda\in[0,1]$ and a real vector $g$ with $\sum\rho_t(i)g_i=0$ and $\left(\sum\rho_t(i)^2g_i^2/h(i)\right)^{1/2}\le C M/\delta$ such that
 \begin{equation}\label{rate:br}
 \begin{aligned}
 \lambda a(\theta)\ee^{2(k_--v)\theta}\ph(\theta)^\ell-M\ph(\theta)^t
 &\le J(\theta)\\
 &\le(1-\lambda)a(\theta)\ee^{2(k_+-v)\theta}\ph(\theta)^\ell+M\ph(\theta)^t,
 \end{aligned}
 \end{equation}
 for all $\theta\in\RR$, where $J(z)=\sum_i \rho_t(i)g_i\exp(2(i-tp)z)$.
\end{enumerate}
\end{lemma}

\begin{proof}
Consider the compact convex set
\[
 \big\{(m_{k_-}(G),-m_{k_+}(H), P_{G,t}-P_{H,t}):G,H\ \text{probability laws}\big\}.
\]
Compactness follows by taking the convex hull of a continuous curve on $[0,1]$ in finite dimensions, separately for each law. If it intersects $[M,\infty)^2\times\{\norm{\Delta}_{\mathcal H}\le\delta\}$, mix each law equally with $\delta_p$. By \eqref{rate:monotone} the resulting gains throughout $I$ have opposite signs and magnitude at least $M\rho_n(k)/2$. By Lemma~\ref{rate:inter}, cost at most $c t/\delta^2$ forces transcript TV at most $1/2$ for $c$ small. At each target count, the sum of the two probabilities of a wrong action is at least $1-\TV$. Equation~\eqref{rate:reg} then forces maximum regret at least $M\rho_n(I)/8>\eps$.

Otherwise strictly separate the two sets. The two gain coefficients are nonnegative by unboundedness and cannot both vanish since both sets include a zero difference in their last projection. Normalize their sum to one. For the remaining coefficient write $-g$, with dual norm $\norm g_*^2=\sum_i\rho_t(i)^2g_i^2/h(i)$. The separating inequality is
\[
 \sup_G\{\lambda m_{k_-}(G)-P_{G,t}g\}
 +\sup_H\{P_{H,t}g-(1-\lambda)m_{k_+}(H)\}
 +\delta\norm g_* < M .
\]
The sum of the suprema is nonnegative by taking $G=H=\delta_p$. Center $g$ by subtracting $\rho_tg$. This preserves the sum, makes each supremum nonnegative and increases the norm by at most a fixed factor. Indeed $\sum h(i)\lesssim1$ by the quadratic and linear lower bounds on $\Phi$, and $\sum\rho_t(i)^2/h(i)\lesssim1$ by \eqref{rate:binpeak}. Evaluating at point masses and multiplying by $\ph^t$ gives \eqref{rate:br}.
\end{proof}
\subsection{One count and an interval}\label{rate:sec:constraints}
We first record estimates common to the two obstructions. Put $J_0=J/p$. The elementary identity
\begin{equation}\label{rate:identity}
 a(\theta)\ph(\theta)/p=2(1-p)\ee^{(1-2p)\theta}\sinh\theta
\end{equation}
removes the denominator in the tilted success probability. For real $x$ with $|x|\le2$, $c p x^2\le\log\ph(x)\le C p x^2$. This follows from $(\log\ph)''(x)=4q(x)(1-q(x))\asymp p$ on that interval. Globally, convexity gives $\log\ph(x)\ge c p\min(x^2,|x|)$.

At a scale $1\le d\le v$ choose
\[
 \delta=K\frac{M d^{3/4}}{p v^{1/4}}.
\]
If alternative (b) of Lemma~\ref{rate:duallem} holds, then, with $\alpha=C/K$,
\begin{align}
 \int_{-\pi/2}^{\pi/2}|J_0(\ii y)|^2\dd y&\le C\alpha^2 d^{-3/2},\label{rate:l2}\\
 |J_0(x+\ii y)|&\le C\alpha v^{1/4}d^{-3/4}\exp(Cv x^2),\quad |x|\le1 .\label{rate:strip}
\end{align}
The first line follows from Parseval and $\max h(i)\le v^{-1/2}$. The second follows from Cauchy--Schwarz and $\sum_i h(i)\exp(4x(i-tp))\le C\exp(Cv x^2)$. For the latter bound split $|i-tp|$ at a large fixed multiple of $v_t$. Up to that point $\Phi(s)\ge c s^2/v_t$, so completing the square suffices. Beyond it take the multiple large enough that $a\log(1+s/v_t)\ge 6$.

We show that these estimates with $\alpha$ arbitrarily small contradict \eqref{rate:br} for the specified choices of $d,w$. This proves
\begin{equation}\label{rate:dimp}
 \eps^2\Cad(p)\gtrsim p\sqrt v\, w^2/d^{3/2}
\end{equation}
by alternative (a). Formally, if the right-to-left comparison failed on a sequence, one could let $K\to\infty$ sufficiently slowly that alternative (a) failed as well. We may pass to subsequences freely. A parametric bound covers the case where the desired factor is bounded. For $q=p\pm16\eps$, both probabilities are interior and each observed bit has divergence $O(\eps^2/p)$ between the two worlds. Apply the chain rule, truncating as in Lemma~\ref{rate:inter}, and include the independent $n$ target bits. If $T_0\eps^2/p$ is sufficiently small, the total variation is below $1/2$ since $n\eps^2/p=\ee^{-2L}$. The action error then forces regret above $\eps$ in one world. Thus $\eps^2\Cad(p)\gtrsim p$.

\subsubsection{The one-count obstruction}
Take $d=d_0$, $w=1$ and $k_-=k_+=k$ nearest $v$. We need this case only when $d^3\le v$, so $L\ge v^{2/3}$ and $b\le d$. Put $r=c_0/\sqrt d$ with small fixed $c_0$. At the two points $\pm r$, the ordering required in \eqref{rate:br} and \eqref{rate:identity} imply
\[
 |2\lambda-1|\le C\sqrt d\exp(-L+C c_0^2 v/d).
\]
In fact the two main terms apart from $\lambda,1-\lambda$ coincide, have opposite signs at the two points and magnitude at least $cp r$. Here $M/p=C_0\ee^{-L}$.

Consider the entire function
\[
 A(z)=(1-p)\ee^{(2(k-v)+1-2p)z}\sinh z\,\ph(z)^{\ell-1}.
\]
It is the common main term before weighting by $\lambda$ or $1-\lambda$, divided by $2p$. Since $v/d\le L$, $\log v=o(L)$, $|\ph(z)|\le\ph(\Re z)$ and $b/d\le1$, we may take $c_0$ small enough that
\[
 |J_0-A|\le\ee^{-L/2}\ \text{on }[-r,r],\qquad
 |J_0-A|\le\ee^{L/100}\ \text{on }|z|\le r.
\]
For the second bound use \eqref{rate:strip} with $\alpha\le1$. In the upper half-disk the harmonic measure of the semicircular arc at $\ii y$ equals $(4/\pi)\arctan(y/r)$, as follows by mapping $z$ to $(r+z)/(r-z)$ in the first quadrant. The submean bound for the logarithm therefore gives $|J_0(\ii y)-A(\ii y)|\le\ee^{-cL}$ on $r/8\le y\le r/4$. Since $|\ph(\ii y)|^2=1-4p(1-p)\sin^2 y$, there $|A(\ii y)|\gtrsim y$. Integration contradicts \eqref{rate:l2} for $\alpha\to0$. By \eqref{rate:dimp} we have the desired factor $p\sqrt v/d_0^{3/2}$.

\subsubsection{The interval obstruction}
Set $d=D_1$, $H=v/d$ and $w=\sqrt d$. By the parametric bound it suffices to consider $H\to\infty$. Then $H\le R$, $b/d\le1/H$. Put
\[
 F(z)=\sqrt d\,J_0(z/\sqrt d),\qquad R_0=\exp(H/4).
\]
We have $R_0=o(d)$ and $HR_0=o(L)$ since $R_0\le(\ee+\min(v,L))^{1/4}$. Equations~\eqref{rate:l2}--\eqref{rate:strip} give
\begin{align}
 \int_{-\pi\sqrt d/2}^{\pi\sqrt d/2}|F(\ii y)|^2\dd y &\le C\alpha^2,\label{rate:Ftrace}\\
 |F(z)|&\le C H^{1/4}\exp\big(C H(\Re z)^2\big),\quad |\Re z|\le\sqrt d.\label{rate:Fgrowth}
\end{align}
At $\theta=\pm1/\sqrt d$ the scaled slack in \eqref{rate:br} is $O(\exp(-L+CH))$. Comparing the two sides at each point forces $\lambda,1-\lambda\ge c>0$. Indeed the two main terms at a fixed point have the same sign and comparable absolute sizes before multiplication by $\lambda$ or $1-\lambda$. Hence $|F(1)|\ge c$. On $0\le r\le R_0$ the slack is $O(\exp(-L+CHR_0))$, so the same bracket gives
\begin{equation}\label{rate:Fre}
 \logp|F(\pm\sqrt r)|\le C(1+\sqrt r)+C r/H.
\end{equation}
Here the linear growth in $\sqrt r$ comes from the band and the quadratic term from the extra depth.

\begin{lemma}[Uniform control from the two axes]\label{rate:axis}
Along the sequence just specified, \eqref{rate:Ftrace}--\eqref{rate:Fre}, $F(0)=0$, conjugation symmetry and $\alpha\le1$ imply that $F$ is locally uniformly bounded on $\CC$.
\end{lemma}
\begin{proof}
The imaginary-axis estimate controls an integral, while the maximum modulus principle needs a pointwise bound. An entire primitive converts one into the other. Set
\[
 P(z)=\int_0^z F(u)^2\dd u,\qquad S=\ee^{H/8}.
\]
Eventually $H<S\le\sqrt d$ and $S^2=R_0$. By \eqref{rate:Ftrace}, $|P(\ii y)|\le C\alpha^2$ for $|y|\le H$. Along a straight segment, \eqref{rate:Fgrowth} and \eqref{rate:Fre} give, for $0\le x,y\le S$ and $z=x+\ii y$,
\[
 \logp|P(x)|\le C(1+x+x^2/H),\qquad
 \logp|P(z)|\le C(\log H+x+y+Hx^2).
\]
Here $C$ can increase to absorb the length of the segment. We will bound $\logp|P|$ by the real part of a holomorphic function, using the trace bound near the imaginary axis and the growth bound farther away.

For this proof write $w=128+\log S-\log|1+z|$ and $t=1+\arg(1+z)$. On $0<x,y<S$ take the region $y<H$ or $8y<wx$. Its boundary follows the imaginary axis up to height $H$, then turns toward the curve $8y=wx$. With the principal logarithm, set
\begin{equation}\label{rate:barrier}
 D(z)=A(1+(1-\ii)z)+Bz^2/H
       -\frac{J\ii Hz^2}{128+\log S-\log(1+z)-\ii}.
\end{equation}
On the closed square $100\le w\le H$ and $1\le t\le 3$ for large $H$, so $D$ is holomorphic on a neighborhood of the closure. The real part of the last term is $JHQ$, where
\[
 Q=\frac{2wxy+t(x^2-y^2)}{w^2+t^2}.
\]
Choose $B\ge C$, then $J$ sufficiently large in terms of $B,C$, and finally $A$ sufficiently large in terms of all three. We verify $\logp|P|\le\Re D$ on each part of the boundary.

On the real axis $Q\ge0$. On the inclined boundary and the outer edges we have $8y\le wx$ and $x+y\ge H$. Thus $2wxy\ge16y^2$, giving $Q\ge(x^2+y^2)/(2w^2)$. On an outer edge $w\le128$. On the inclined boundary $x^2=64y^2/w^2$. In either case $HQ\gtrsim Hx^2+y^2/H$, so the last term absorbs the quadratic growth and the negative part of $B\Re(z^2)/H$.

On the imaginary segment and on the connector $\{y=H,\,wx\le8H\}$, both coordinates are at most $H$ since $w\ge100$. Hence $w\ge H/16$ eventually and $HQ\ge -C' y$ for an absolute $C'$. The connector has $x\le128$, so its growth bound is $O(H)$. The trace bound controls the imaginary segment. The linear term with coefficient $A$ suffices on both.

The maximum modulus principle applied to $P\exp(-D)$ gives the bound throughout the region. On each fixed square $0\le x,y\le r$ we have $w\asymp H$, hence $HQ=O_r(1)$ and $|P|$ is uniformly bounded. The same argument for $P(-z)$ and conjugation symmetry cover the other quadrants. Cauchy's estimate on unit circles bounds $|P'|=|F|^2$ on every fixed disk. The finitely many earlier functions are bounded on each such disk by continuity.
\end{proof}

To see the contradiction directly, suppose $\alpha\to0$ and choose $\eta\downarrow0$ with $C\alpha^2\le\eta<1$. On the right half of the unit disk set $b(u)=2u-u^2$. Its real part is nonnegative on the diameter and at least one on the semicircle, since there $\Re b=1+2\Re u(1-\Re u)$. If $M\ge1$ bounds $|P|$ on $|z|\le8$, the maximum modulus principle gives $|P(8u)\eta^{b(u)}|\le M\eta$. On $|z-1|=1/2$ we have $|z/8|\le1/4$ and $\Re b(z/8)\le3/4$. Thus $|F(1)|^2=|P'(1)|\le 2M\eta^{1/4}$, contradicting $|F(1)|\ge c$. This proves $\eps^2\Cad(p)\gtrsim p\sqrt{v/D_1}$.

\subsection{A matching design with complete records}\label{rate:sec:upper}
The key is to learn the sign approximately when the range of plausible thresholds is wide. A comparison at count $k$ may then behave as if it were made several counts to either side. That freedom reduces its variance. We first state the estimates needed for this search and then construct the scores.

\subsubsection{A score for a shifted sign comparison}
Use only $l=\max\{1,\floor{\delta_0\ell}\}$ extra trials, with a sufficiently small fixed $\delta_0$. In the upper-bound proof reset $t=n+l$ and $b=lp$. Ignoring suffixes of the full records changes each scale by at most fixed factors. We still charge $n+\ell\le2n$ per record. Recompute $D_1$ with this $b$. In this regime $d_0\asymp l$ still holds.

Let $S_t$ be the training total of the $t$ bits used. At count $k$ consider a finitely supported real sequence $(K_h)_{h\in\ZZ}$ and its exponential sum
\begin{equation}\label{rate:expoly}
 J(z)=\sum_h K_h\exp(2(h-b)z),\quad
 g_k(k+h)=p\frac{\rho_n(k)}{\rho_t(k+h)}K_h .
\end{equation}
The score vanishes off this support. In the construction $0\le k+h\le t$ for every nonzero coefficient. For real $\theta$ it is convenient to use $P$ defined by
\[
 J(\theta)=\frac{a(\theta)}{p}\ph(\theta)^l P(\theta),\qquad
 \mu_k=\E_G g_k(S_t)=\rho_n(k)\int a(\theta)L_{n,k}(\theta)P(\theta)\dd G .
\]
In the rest of this appendix $\mu_k$ denotes the score mean. We construct $J$ directly as an entire exponential sum. Values of a ratio at a removable point may be assigned by continuity. The basic unfiltered polynomial is
\begin{equation}\label{rate:base}
 J_{\rm base}(z)=(1-p)(\ee^{2z}-1)\ee^{-2bz}(1-p+p\ee^{2z})^{l-1}.
\end{equation}

For resolution $u\in\{0,1,\ldots,\floor{\sqrt v}\}$ a useful guarantee is
\begin{equation}\label{rate:signbr}
 m_{k-u}-E_{\rm bias}\le \mu_k/\rho_n(k)\le m_{k+u}+E_{\rm bias}.
\end{equation}
Here and below $m$ denotes the normalized gain in \eqref{rate:monotone}. On any real interval where
\begin{equation}\label{rate:multiplier}
 \exp(-2u|\theta|)\le P(\theta)\le\exp(2u|\theta|)
\end{equation}
holds, the inequalities follow pointwise. For negative $\theta$ the multiplier comparison reverses upon multiplication by $a(\theta)<0$. To allow an additive error it suffices to bound the remaining integrands in absolute value. The slack in \eqref{rate:multiplier} at $u>0$ is the main freedom in the design.

\begin{lemma}[Scores at different resolutions]\label{rate:scorelemma}
Let $k,u$ be integers with $|k-v|\le\sqrt v\log v$ and $0\le u\le\sqrt v$. Given a sufficiently large fixed $H_0$, one can choose a small $\delta>0$, the suffix fraction $\delta_0>0$ and a scale $1\le s\le\sqrt v$ with $s^2\asymp D_1$ so the following holds simultaneously for all such $k,u$ and large $n$. There is a score \eqref{rate:expoly}, independent of $G$, with
\begin{equation}\label{rate:energy}
 E_u=\begin{cases}
 d_0^{-3/2} &u=0,\\
 s^{-3}(1+\log(s/u))^{3/2}&1\le u\le s,\\
 u^{-3}& u>s.
 \end{cases}
\end{equation}

Its support lies in $|j_h|\le\delta v$, $j_h=2(h-b)$, and
\begin{equation}\label{rate:ek}
 \sum_h\exp(H_0 j_h^2/v)|K_h|^2\le C E_u .
\end{equation}
For some sufficiently large fixed $A$, on $|\theta|\le A$ the multiplier satisfies \eqref{rate:multiplier} and $P\ge 1/2$. On $|\theta|>A$, $L_{n,k}\le1$ and both $|a L_{n,k}P|$ and $|a L_{n,k\pm u}|$ are bounded by $\eps\ee^{-cv}$. Thus \eqref{rate:signbr} holds with $E_{\rm bias}=2\eps\ee^{-cv}$.
\end{lemma}

\subsubsection{Uniform control of the variance}
Put $z_k=(k-v)/\sqrt v$. We claim that, for any sufficiently small fixed $\eta>0$ and $H_0$ large enough in terms of $\eta$,
\begin{equation}\label{rate:varbound}
 \E_G g_k^2\le C p^2 E_u v^{-1/2}\exp(-c z_k^2)
      + C p\sqrt v E_u\exp(3\eta z_k^2)|\mu_k|.
\end{equation}
The linear term prevents the proof from requiring uniformly small second moments at parameters far from the indifferent case.

For $i=k+h$ and $|j_h|\le\delta v$, Stirling's inequality gives
\begin{align}
 \rho_n(k)&\le C v^{-1/2}\exp(-c z_k^2),\label{rate:stirling}\\
 \rho_n(k)/\rho_t(i)&\le C\exp(\eta z_k^2+C_\eta j_h^2/v).\nonumber
\end{align}
In fact at deviation $d$ the exponent is $F_m(d)=m\,\KL(\Bin(1,p+d/m)\Vert\Bin(1,p))$. By convexity $F_t(d)\le F_n(d)$. In our range $F_m''(d)\asymp1/(mp)$ and $F_m'(0)=0$. Moving the deviation from $k-v$ to $k-v+j_h/2$ therefore costs at most $C(|z_k j_h|/\sqrt v+j_h^2/v)$. The Stirling prefactors are comparable since the central success rates remain between fixed multiples of $p$ and bounded away from one.

We also have
\begin{equation}\label{rate:likeratio}
 L_{t,i}(\theta)\le C\exp(\eta z_k^2+C_\eta j_h^2/v)(1+L_{n,k}(\theta)).
\end{equation}
For $|\theta|\le1$ and $|\theta|\le C_*|z_k|/\sqrt v$, keep $L_{n,k}$, use $\ph\ge1$ and apply Young's inequality to $j_h\theta$. For larger $|\theta|\le1$ take $C_*$ large enough to let the negative quadratic in $-n\log\ph$ absorb $2(k-v)\theta$ and complete the square in the remaining terms. For $|\theta|>1$, $|k-v|=o(v)$ and small $\delta$ and the linear lower bound on $\log\ph$ make the left side at most one.

Next,
\begin{equation}\label{rate:mass}
 \int L_{n,k}\dd G\le C\left(\exp(2|z_k|)+
                   \frac{\sqrt v\,|\mu_k|}{p\,\rho_n(k)}\right).
\end{equation}
On the adverse half-line $(k-v)\theta\le0$, $L_{n,k}\le1$ and $|a L_{n,k}P|\le C p/\sqrt v$. For the second inequality use $|a(\theta)|\le Cp|\theta|$ for $|\theta|\le1$, the Gaussian factor $\exp(-cv\theta^2)$ and the multiplier bound from the lemma. For $|\theta|>1$ use $|a(\theta)|\le Cp\exp(2|\theta|)$ and $\exp(-cv|\theta|)$. Off $[-A,A]$ apply the tail bound in the lemma. On the favorable half-line with $|\theta|\le1/\sqrt v$ the likelihood is at most $\exp(2|z_k|)$. Elsewhere on the working interval $|a|\ge c p/\sqrt v$, $P\ge1/2$, and the sign of $aP$ is fixed there. Cancellation by the adverse half-line and the omitted tails is at most $Cp/\sqrt v$. These facts imply \eqref{rate:mass}.

Substitute \eqref{rate:stirling}--\eqref{rate:mass} into
\[
 \E_G g_k^2=p^2\sum_h\rho_n(k)\,\frac{\rho_n(k)}{\rho_t(k+h)}|K_h|^2
             \int L_{t,k+h}\dd G
\]
and apply \eqref{rate:ek} with $H_0$ large enough to absorb both quadratic factors in $j_h$. Take $3\eta$ smaller than the constant in the first line of \eqref{rate:stirling} to absorb $\exp(2|z_k|)$ as well. This proves \eqref{rate:varbound}. In particular the coefficient of $|\mu_k|$ is at most $\exp(O(\log^2 v))$.

\subsubsection{Exterior counts}
For $|k-v|>\sqrt v\log v$ use the unbiased score $g=\one_{\{S_n=k\}}(X_{n+1}-p)$ from the first $n+1$ bits. Its second moment is at most
\begin{equation}\label{rate:extrisk}
 C\sqrt v\big(\exp(-c\log^2 v)+|a_{G,k}|\big).
\end{equation}
Indeed $\E_G g^2\le P_{G,n}(k)$. If $|q-p|\le1/\sqrt v$ or if $q-p$ has sign opposite to $k-v$, Hoeffding gives $b_{n,k}(q)\le C\exp(-c\log^2 v)$. On the remaining set $(q-p)b_{n,k}(q)$ has fixed sign and absolute value at least $b_{n,k}(q)/\sqrt v$. Integrating gives \eqref{rate:extrisk}, including the possible cancellation from the first set.

\subsubsection{Search, sample splitting and regret}
Partition central counts into consecutive blocks of $\floor{\sqrt v}$ cells, apart from a possibly shorter final block. If $z_*$ denotes the normalized position at the start of a block, the ratio of its largest to smallest $\rho_n(k)$ is at most $C\exp(C|z_*|)$. This follows by summing the adjacent log ratios $\log((n-k)p/((k+1)(1-p)))$ over the block. There are $O(\log v)$ blocks and $|z_*|\le\log v$. Apart from the last block the starting positions in these units are separated by at least $1/2$.

\begin{enumerate}
\item Within a block maintain an unresolved interval of width $w$ in cells. While $w>16$, take a middle count $k$ and $u=\floor{w/8}$. Use a fresh batch to estimate the sign of $\mu_k$ by the sample mean of the score in Lemma~\ref{rate:scorelemma}.
\item For a nonnegative estimate assign action $1$ to the rightmost $\floor{w/4}$ cells. Otherwise assign action $0$ to the leftmost $\floor{w/4}$ cells. Remove the assigned cells.
\item For the remaining cells estimate their individual signs using $u=0$ and one further fresh batch.
\end{enumerate}
At each assignment, the remaining cells form an interval. A cell $j$ mistakenly assigned on the right has $m_j<0$ and $\mu_k/\rho_n(k)\le m_{k+u}+E_{\rm bias}\le m_j+E_{\rm bias}$. The reversed inequality holds on the left. In either case its regret is at most
\[
 \frac{\rho_n(j)}{\rho_n(k)}
 |\mu_k|\one_{\{\text{estimated sign differs from the mean sign}\}}
 +\rho_n(j)E_{\rm bias}.
\]
Each cell is charged once. The bias terms therefore sum to at most $E_{\rm bias}$. This use of the actual cell weight is important when the target precision is very high.

On $m$ fresh records, if $\E g^2\le V+W|\mu|$, Chebyshev gives
\begin{equation}\label{rate:cheb}
 \E\big[|\mu|\one_{\{\text{sign error}\}}\big]\le \sqrt{V/m}+W/m .
\end{equation}
For $|\mu|\le\sqrt{V/m}$ this is immediate. Otherwise bound the sign error probability by $(V+W|\mu|)/(m\mu^2)$. All decisions at an individual step are conditional on the earlier batches for that block.

Fix the batch partition before observing any data. Each width $w>16$ shrinks to $w-\floor{w/4}\le13w/16$ regardless of the estimated sign. Since $(13/16)^4<1/2$, each block visits a dyadic class $2^j s\le w<2^{j+1}s$ at most four times. For each relevant class reserve four disjoint batches of $\floor{N2^{-|j|/2}/64}$ records each, plus two separate batches of $\floor{N/4}$ records for the terminal and exterior tests. This fits since $\sum_{j\in\ZZ}2^{-|j|/2}=3+2\sqrt2<6$. The sizes are at least $N/v^C$ for large $v$ since $|j|=O(\log v)$ and $N\ge\ee^{2L}$.

Process classes in decreasing order, synchronizing blocks by visit number within a class. At a given visit, all active counts and resolutions are determined by earlier batches. Conditional on those batches, the common fresh batch has its original product law, so \eqref{rate:cheb} applies to every active block. Add the conditional expected losses and then average over the past. This argument permits arbitrary dependence between the decisions made on the same batch. The terminal tests use one shared batch in the same way.

For the leading term of \eqref{rate:cheb}, sum $\exp(-c z_*^2+C|z_*|)$ over blocks and apply \eqref{rate:varbound}. Up to the common factor $C p v^{-1/4}/\sqrt m$, a visit costs
\[
 w\sqrt{E_u}\lesssim
 \begin{cases}
 w^{-1/2} & w\ge16s,\\
 w\,s^{-3/2}(1+\log_+(s/w))^{3/4}& w<16s.
 \end{cases}
\]
For $w\ge 16s$ the class costs are $O(s^{-1/2}2^{-j/4})$ after accounting for batch fractions. For $w<s$ they are $O(s^{-1/2}2^{3j/4}(1+|j|)^{3/4})$. Both series are summable. The bounded number of classes between $s$ and $16s$ has the same order. The last (at most) 16 cells in each block cost $O(d_0^{-3/4})$ in the same units. The square roots of the terms independent of the mean in \eqref{rate:extrisk} sum to less than any inverse power of $v$.

All linear terms in \eqref{rate:cheb} together cost at most $\exp(O(\log^2 v))/N$, including batch fractions, block ratios and exterior tests. Thus
\[
 \sup_G\Reg_G\le\frac{C}{v^{1/4}\sqrt N}(s^{-1/2}+d_0^{-3/4})
             +\frac{\exp(O(\log^2 v))}{N}+2\eps\ee^{-cv}.
\]
Taking $N=\ceil{C_4\ee^{2L}\max\{\sqrt{v/D_1},\sqrt v/d_0^{3/2}\}}$ makes the first term at most $\eps/2$ for fixed large $C_4$. The other terms are $o(\eps)$ since $L\asymp v$. Multiplication by $n+\ell$ gives the upper bound in \eqref{rate:eq:quant}, subject to the score lemma.

\subsubsection{Output as a threshold}
For a realized action vector $U$, replace it by a rightmost threshold $V$ having the same $\rho_n$-weighted total, allowing one fractional entry at $k_0$. For every $G$,
\[
 \sum_k a_{G,k}(V_k-U_k)=\sum_k \rho_n(k)(m_k-m_{k_0})(V_k-U_k)\ge0
\]
by monotonicity. The fractional action can be randomized, or rounded at $1/2$ at the cost of at most doubling regret for every $G$. This transformation uses the known $p$ only.

\subsection{Construction of the scores}\label{rate:sec:filters}
We prove Lemma~\ref{rate:scorelemma}. For a fair fallback, $\ph(z)=\cosh z$ and $J_{\rm base}(z)=\sinh z\cosh^{l-1}z$. The real axis controls which decisions the score can reverse. The imaginary axis controls its variance. To satisfy both constraints we use an entire function that stays close to one on the negative real axis and decays rapidly on the positive real axis, evaluated at $-s^2\sinh^2 z$.

\subsubsection{A common route to the coefficient bounds}
Choose small fixed $x_0>0$ and $\gamma>0$ with $1/(2\gamma)>H_0$, and then take $0<\delta<\gamma x_0/4$. It suffices to show
\begin{equation}\label{rate:angular}
 \frac{1}{2\pi}\int_{-\pi}^{\pi}|J(x+\ii y)|^2\dd y
 \le C E_u\exp(\gamma v x^2),\qquad |x|\le x_0 .
\end{equation}
A finite grid suffices for this implication. Write $a_h=j_h/(\gamma\sqrt v)$, $M=C E_u$ and $m=1+\floor{x_0\sqrt v}$. The support condition gives $|a_h|<m$. Parseval at $x=\pm r/\sqrt v$ for each integer $0\le r<m$ and addition of the two bounds give
\[
 \sum_h |K_h|^2\exp(2\gamma |a_h|r-\gamma r^2)\le2M.
\]
For each $h$ use $r=\floor{|a_h|}$. Completing the square and applying $r\le |a_h|\le\gamma a_h^2/2+1/(2\gamma)$ gives
\[
 \frac{\gamma a_h^2}{2}
 \le\gamma+\frac1{2\gamma}-r+2\gamma|a_h|r-\gamma r^2 .
\]
Each coefficient can thus be charged to one grid point. Summing with weights $\ee^{-r}$ gives $\sum_h |K_h|^2\exp(j_h^2/(2\gamma v))\le 4M\exp(\gamma+1/(2\gamma))$, proving \eqref{rate:ek}. This finite summation is formalized as \texttt{gridEnergy} (\cref{app:lean}).

We construct only coefficients with $|j_h|\le\delta v$. These shifts are admissible since $k=v+o(v)$ and $t=2v+l$.

On a fixed strip $|x|\le 2x_0$ put $d_y=|\sin y|$. Tilting by $x$ gives $|\ph(x+\ii y)|^2=\ph(x)^2(1-4q(x)(1-q(x))\sin^2 y)$. Thus
\begin{equation}\label{rate:baseang}
 |J_{\rm base}(x+\ii y)|\le C(|x|+d_y)\exp(Cb x^2-cb d_y^2).
\end{equation}
This follows directly from the hyperbolic form of the base polynomial. In particular the unfiltered energy is $O(l^{-3/2})$ in \eqref{rate:angular}, since $1+l x^2$ can be absorbed by an exponential. This proves the singleton bound with $P=1$ since $d_0\asymp l$.

For every $u>s$ take $J_{\rm base}$ times the triangular multiplier
\[
 P(z)=\sum_{r=-u}^u\frac{u+1-|r|}{(u+1)^2}\exp(2rz).
\]
It is at least one on the real line by symmetry and obeys \eqref{rate:multiplier}. The factor $(\ee^{2z}-1)P(z)$ has $O(u)$ coefficients of size at most $(u+1)^{-2}$ by differencing. Parseval and $|\ph(x+\ii y)|^{l-1}\le\exp(Cb x^2)$ give \eqref{rate:angular} with $C u^{-3}\exp(Cu|x|+Cb x^2)$ in place of its right side. Since $u\le\sqrt v$, the desired bound follows, reducing $\delta_0$ if necessary.

Both constructions have shifts bounded by $l+2\sqrt v$. For $|\theta|>A$ the factor $\cosh^{-n}\theta\le\exp(n\log2-n|\theta|)$ dominates $\exp(2(|k-v|+u)|\theta|)$, so choosing $A$ large in terms of $c_+$ gives the asserted tails.

\subsubsection{A localized entire function}
The remaining tests at $1\le u\le s$ will use the following kernels. Take $m=\ceil v$, $H=\sum_{j=1}^m 1/j$ and $\sinc z=\sin z/z$, continued at zero. Put
\[
 K(z)=\sinc(z)\prod_{j=1}^m\sinc(z/(jH)),\quad
 P_0=\ceil{C_6\log(\ee+s/u)},\quad W=4P_0.
\]
Let $V(z)=K(z)^8\sinc(z/P_0)^{2P_0}$ and
\[
 F(z)=\frac{\displaystyle\int_{z-W}^{\infty+\ii\Im z}V(w)\dd w}
                {\displaystyle\int_{-W}^{\infty}V(w)\dd w}.
\]
The integral follows a horizontal ray. The basic inequality
$|\sinc z|\le\exp(|\Im z|)\min(1,1/|\Re z|)$ follows by the integral representation and the bound on $|\sin z|$. The factors with $j\le|\Re z|/(2H)$ therefore yield
\[
 |K(z)|\le C(1+|\Re z|)^{-1}
              \exp(2|\Im z|-c\min(|\Re z|/H,m)).
\]
The denominator defining $F$ is bounded above and below by absolute constants. For the lower bound integrate on a fixed small interval about zero. There the sum of squares of the scales of the sinc factors, including multiplicities, is bounded, so the product is bounded below. The integrable decay in horizontal strips shows that $F$ is entire with derivative $-V(z-W)/\int_{-W}^\infty V$. We have $F(0)=1$, $0\le F\le2$ on $\RR$ and
\begin{align}
 0\le F(x)-1&\le C4^{-2P_0}\min(1,|x|),\quad x\le0,\label{rate:Freal}\\
 |F(z)|&\le\frac{C\exp(C|\Im z|-c\min((\Re z-W)_+/H,m))}
                      {(1+(\Re z-W)_+)^7}.\label{rate:Fdecay}
\end{align}
The first estimate uses $|\sinc(w/P_0)|\le1/4$ for $w\le-W$. For the second integrate the bound for $K^8$ along the ray. In particular $|F'(x)|\lesssim(1+(x-W)_+)^{-8}$ for real $x$.

\subsubsection{Angular estimate for the narrow comparisons}
Choose $D'=s^2=c_7 D_1$ with $c_7>0$ small. Here $H\asymp\log v$, $W\lesssim H$ and $D'\sin^2 y/H\le m$. For $z=x+\ii y$, put $Y=-\sinh^2 z$. Direct expansion yields
\[
 \Re Y\ge d_y^2-Cx^2,\qquad |\Im Y|\le C|x|d_y.
\]
Apply \eqref{rate:Fdecay} to obtain
\begin{equation}\label{rate:Fbound}
 |F(D'Y)|\le C(1+D'd_y^2/W)^{-7}
 \exp(C D'x^2+C D'|x|d_y-c D'd_y^2/H).
\end{equation}
To obtain the algebraic factor use $cD'd_y^2\le(D'\Re Y-W)_++W+C D'x^2$ and absorb $(1+C D'x^2)^7$ into the exponential. For the exponential damping, use $\min((D'\Re Y-W)_+/H,m)\ge c' D'd_y^2/H-C D'x^2-C$, since $D'd_y^2/H\le m$. The upper bound on $W/H$ affects the multiplicative constant only.

After multiplying by \eqref{rate:baseang}, use half the damping in $d_y^2$ and Young's inequality to absorb the mixed term. The remaining coefficient of $x^2$ is bounded by a constant times
\[
 b+D'+\frac{(D')^2}{b+D'/H}\lesssim(\delta_0+c_7+c_7^2)v+1.
\]
Indeed $H/R\to1$ in this regime. For $D'=c_7 v/R$ the fraction is at most $D'H\le 2c_7v$ eventually, and for $D'=c_7\sqrt{vb}$ it is at most $(D')^2/b=c_7^2v$. Taking small constants permits any prescribed positive exponent coefficient in \eqref{rate:angular}. Finally
\[
 \int_{-\pi}^{\pi}(d_y^2+x^2)(1+D'd_y^2/W)^{-14}\dd y
 \le C(W/D')^{3/2}(1+D'x^2).
\]
This follows by comparing the sine with distance to its zeros. 
Thus $J_{\rm base}(z)F(-D'\sinh^2 z)$ satisfies \eqref{rate:angular} with $E_u$ as in \eqref{rate:energy}. It remains to realize this analytic function using finitely many count coefficients.

\subsubsection{Polynomial truncation and the real-axis bounds}
Keep $1\le u\le s$. Use $A>2x_0+2$ chosen above. For $B_A=\exp(2A)$ set $Q(w)=F(D'w)$ and take its Taylor polynomial $Q_0$ through degree $d_*=\floor{\delta v/8}$. On $|w|\le2B_A$, \eqref{rate:Fdecay} gives $|Q(w)|\le C\exp(CD' B_A)$. With $c_7$ sufficiently small, Cauchy's coefficient bound therefore gives
\[
 \sup_{|w|\le B_A} \big(|Q-Q_0|+|Q'-Q_0'|\big)
 \le C(1+d_*)\exp(CD' B_A)2^{-d_*}\le\exp(-c v).
\]
Let $P(z)=Q_0(-\sinh^2 z)$ and $J=J_{\rm base}P$. The multiplier has only even modes and $|j_h|\le l+2d_*\le\delta v$. On $|\Re z|\le x_0$, $|\sinh z|^2\le\cosh^2 x_0<B_A$. The exponentially small uniform error preserves \eqref{rate:angular}, using \eqref{rate:baseang}, $E_u\gtrsim v^{-3/2}$ and small $\delta_0$.

For $|\theta|\le1$, integrate the derivative error from $0$ to $-\sinh^2\theta$. Since $Q_0(0)=Q(0)=1$ and $\sinh^2\theta\le C\theta^2$, this costs at most $C\ee^{-cv}\theta^2$. Together with \eqref{rate:Freal} this gives
\[
 |P(\theta)-1|\le C4^{-2P_0}\min(1,D'\theta^2)+C\ee^{-cv}\theta^2
 \le\min(1/4,u|\theta|/2).
\]
Indeed $\min(1,D'\theta^2)\le s|\theta|$, and $C_6$ can make $4^{-2P_0}$ arbitrarily small compared with $u/s$. This gives \eqref{rate:multiplier}. For $1\le|\theta|\le A$, $1\le Q(-\sinh^2\theta)\le2$, so $1/2\le P\le3$, which suffices since $u\ge1$. Finally, for $|\theta|>A$ the same coefficient bound and $|\sinh\theta|^2\le B_A\ee^{2(|\theta|-A)}$ give
\[
 |P(\theta)|\le C\exp(CD' B_A+2d_*(|\theta|-A)).
\]
Take $A$ so large that $n(A/2-\log 2)> L+2v$ and $c_7$ so small that $CD'B_A\le v$. The bound on $\cosh^{-n}\theta$ then yields the claimed tail estimates, since $2|k-v|+2d_*+2u\le n/2$. Endpoints follow by continuity of the weighted likelihoods.

\paragraph{Order of choices.}
First fix the small variance exponent $\eta$ in \eqref{rate:varbound} and the required energy weight $H_0$. Choose $x_0,\gamma,\delta$ for \eqref{rate:angular}, then $\delta_0<\delta/4$ small enough to absorb the base exponent. Thus $l\le1+2\delta_0 v$ leaves room for both $2\sqrt v$ and $2d_*$ in the support bound for large $v$. Fix $A$ from $c_+$ and $C_6$ from \eqref{rate:Freal}. The dependence of \eqref{rate:Fbound} on $C_6$ through $W/H$ affects only a prefactor. Finally decrease $c_7$ to meet the angular bound and $CD'B_A\le\min(v,(\log 2)d_*/2)$, possible since $D_1\le v$ and $d_*/v\to\delta/8$. Only now take $v$ sufficiently large, uniformly in $\ell,k,u$. This proves Lemma~\ref{rate:scorelemma} and completes the proof of \cref{thm:depth-penalty}.
\endgroup

%% file: sections/appendix/H_estimator.tex
\Appstart
\section{When does averaging over splits attain the optimal rate?}
\label{app:estimator}

The complete-record designs in \cref{sec:syn,sec:exp-math500} fit a single threshold by averaging over all splits of a record. This removes the randomness of the split, but a small training sample can still miss a consequential type of task. We quantify the cost of that event and give a decision rule that limits its effect.

\subsection{An exact objective and a deployment rule}
Given $N$ independent records of length $n+\ell$, write $S_i$ for record $i$'s total. For a uniform split into blocks of length $n$ and $\ell$, let $K$ count successes in the first block. Define
\[
 A=K/n-p,\quad Y=(S-K)/\ell-p,\quad
 U_j(S)=\E[Y\ind\{K\ge j\}\mid S],\quad
 \sigma^2=\tfrac14(1/n+1/\ell).
\]
Choose $\widehat j$ from $0,\ldots,n+1$ to maximize $N^{-1}\sum_i U_j(S_i)$. Thus even the action that always uses the fallback is available. On the target, the fitted rule continues for $K\ge\widehat j$.

\begin{theorem}[Risk of a single fit over all splits]\label{thm:split-risk}
For $p=1/2$, $\ell=n$, sufficiently large $n$ and all $N\ge2$, every exact maximizer satisfies
\[
 \sup_G \Reg_G(\widehat j)\asymp \frac1N+\frac1{\sqrt{nN}}.
\]
For any $p\in[0,1]$ and $n,\ell,N\ge1$, take $w=\sigma\sqrt N$. Follow the fitted rule when $|A|\le w$ on the target, and otherwise continue exactly when $A>0$. This rule has regret at most $41\sigma/\sqrt N$ uniformly in $G$.
\end{theorem}

At $p=1/2$ and $\ell=n$, the half-width is $\sqrt{N/(2n)}$. For $N\ge n/2$ it covers every possible count, so the safeguard leaves the fitted rule unchanged, including the $45\times16$ design on MATH500. This identity holds for any fitted threshold.

The exact fit attains the optimal order for the $N=n$ long records in \cref{fig:depth}. If $N=\lceil\sqrt n\rceil$, its worst-case regret has order $n^{-1/2}$ and the change at deployment brings it down to order $n^{-3/4}$. Both rules use the same training records. The safeguard acts at deployment. The screen in Proposition~\ref{prop:screen} acts during training and changes the number of retests.

\subsection{From training disagreements to population loss}

Write $P$ for the law of a randomly split record and $P_N$ for the empirical average over one independent random split per record. Put $\mu=\E[Y\mid K]$, $B=\ind\{\mu\ge0\}$, $f=|\mu|$ and $z=(1-2B)(Y-\mu)$. Choose a threshold version of $B$ on null counts. The disagreement sets of candidate thresholds with $B$ form two finite chains under inclusion, one on each side. For the selected set $\widehat D$, the regret on a fresh target is $\E P(f\ind_{\widehat D})$.

\paragraph{A bound for a selected set.}
For $0\le h\le H$ and any data-dependent selection $D$ from these chains,
\begin{equation}\label{eq:chosen-set}
 \E P(h\ind_D)\le2\E P_N(h\ind_D)+16H/N .
\end{equation}
Assume $H>0$. For $b>0$, fix the smallest set $D_0$ on each chain with $P(h\ind_{D_0})\ge b$, skipping empty choices. If $P(h\ind_D)\ge b$ and $P_N(h\ind_D)<b/2$, then on one chain $P_N(h\ind_{D_0})<P(h\ind_{D_0})/2$. For the fixed set, let $X=h\ind_{D_0}/H$. Convexity gives $\E\exp(-X)\le1-(1-\ee^{-1})\E X$. Applying Markov's inequality to the product over records bounds this event by $\exp(-Nb/(8H))$, since $1/2-\ee^{-1}>1/8$. Thus
\[
 \Prb\{P(h\ind_D)\ge b\}\le\Prb\{2P_N(h\ind_D)\ge b\}+2\exp(-Nb/(8H)).
\]
Integration over $b>0$ proves \eqref{eq:chosen-set}, including selection by the totals.

\paragraph{Why the additive term matters.}
The bound remains useful when selection makes the empirical loss zero. For example, with eight training records of length 128 the event in \cref{app:rare} alone forces expected regret of at least $0.4076$ percentage points under the specified two-point population. This loss comes from missing a task type, even after every possible split has been averaged.

\clearpage
\subsection{Upper bounds for the two deployment rules}

\paragraph{A single batch suffices.}
Allow a shortfall of at most $\rho\ge0$ from the optimal average score. On a disagreement, the difference between the selected and Bayes actions times $Y$ equals $z-f$. Conditional on the training totals the selected threshold is fixed, while $U_j$ averages over the unobserved splits. Comparing the selected score with the Bayes threshold and then averaging over totals gives
\[
 \E P_N(f\ind_{\widehat D})\le \rho+\E P_N(z\ind_{\widehat D})
 \le \rho+\E\sup_D |P_N(z\ind_D)|.
\]
Condition on the first-block counts $K_i$. The $z_i$ are then independent and centered. On each chain group equal counts and sum in order of entry. The resulting partial sums form a martingale, so the $L^2$ maximal inequality bounds the conditional expected maximum absolute sum by $2(\sum_i\E[z_i^2\mid K_i])^{1/2}$. Summing the bounds for the two chains and using Jensen's inequality gives $4\sigma/\sqrt N$ after normalization, since
\[
 \E z^2+\E(\mu-A)^2=\E(Y-A)^2\le\sigma^2
\]
by conditional orthogonality and independence of the two blocks given the success rate. Apply \eqref{eq:chosen-set} with $h=f\le1$ to get $16/N+8\sigma/\sqrt N+2\rho$.

\paragraph{Limiting the fitted cutoff.}
Take $h=\ind\{|A|\le w\}\min(f,2w)$. The modified rule incurs pointwise conditional regret at most
\[
 h\ind_{\widehat D}+(\mu-A)^2/w .
\]
Outside the band, disagreement between the empirical and Bayes actions implies $|\mu-A|\ge f+w$. Inside, if $f>2w$, the omitted part $f-2w$ is at most $(f-w)^2/w\le(\mu-A)^2/w$. Since $h\le f$, the same training bound and \eqref{eq:chosen-set} with $H=2w$ give
\[
 32w/N+8\sigma/\sqrt N+\sigma^2/w+2\rho=41\sigma/\sqrt N+2\rho .
\]

\subsection{A rare task forces the extra term}\label{app:rare}
Set $p=1/2$, $\ell=n$ and $G=(1-1/N)\delta_{3/8}+N^{-1}\delta_{5/8}$. When $s<n$, $K$ given $S=s$ has support $0,\ldots,s$ and mean $s/2$. Restricting to $K\ge j$ can only raise that mean, so
\[
 U_j(s)\le \Prb(K\ge j\mid s)\left(\frac{s}{2n}-\frac12\right)<0\quad(j\le s),
 \qquad U_j(s)=0\quad(j>s).
\]
Let $a=\lceil11n/16\rceil$. On the event $E$ that all training rates equal $3/8$ and $a\le\max_i S_i<n$, every exact maximizer exceeds $a$. For $S\sim\Bin(2n,3/8)$,
\[
 \Prb(E)=(1-1/N)^N\big(\Prb(S<n)^N-\Prb(S<a)^N\big).
\]
Uniformly for $2\le N\le n$, the first factor is at least $1/4$ and the bracket tends to one by binomial concentration. With $b_q(k)=\Prb(\Bin(n,q)=k)$ the contribution from target counts at most $a$ is at least
\[
 \frac{\Prb(E)}{8N}\sum_{k=0}^a\pmax{b_{5/8}(k)-(N-1)b_{3/8}(k)} .
\]
On $n/2<k\le a$ the first mass sums to $1-o(1)$ and the subtracted mass to at most $n\exp(-cn)$. This gives $\Omega(1/N)$ for $N\le n$. For $N\ge n$, the finite cost floor in \cref{thm:linear-depth} gives $\Omega(1/\sqrt{nN})$, completing the proof.

The formal proof also covers a single record. For every $n,N\ge1$, writing $u=N^{-1}+(nN)^{-1/2}$, the exact fit at $p=1/2$ and $\ell=n$ has worst-case regret between $u/32768$ and $16u$, including randomized tie breaking (\texttt{FitOrderedResult.lean}).

\paragraph{Numerical selection.}
The scripts round mean scores to 11 or 12 decimals before breaking ties. Rounding can turn a strictly negative score into zero. The lower bound uses exact maximization, while the upper bounds allow a certified score shortfall $\rho$. If each computed mean score is within $d$ of its exact value, then $\rho\le2d$, so the risk bound increases by at most $4d$. This requires control of all numerical errors leading up to the final rounding. The supplement evaluates the rare-task bound using integers.